\documentclass{article}

\usepackage{microtype}
\usepackage{graphicx}
\usepackage{subcaption}
\usepackage{booktabs} 

\usepackage{hyperref}

\usepackage[preprint]{icml2027}

\usepackage{amsmath}
\usepackage{amssymb}
\usepackage{mathtools}
\usepackage{amsthm}
\usepackage{enumitem}

\usepackage[capitalize,noabbrev]{cleveref}

\newcommand{\cls}[1]{\textit{\textsf{#1}}}
\newcommand{\tstar}{t^{*}}
\newcommand{\E}{\mathbb{E}}
\newcommand{\Gig}{G_{\mathrm{IG}}}
\newcommand{\Gw}{G_{\mathrm{within}}}
\newcommand{\Gc}{G_{\mathrm{cls}}}
\newcommand{\snr}{\mathrm{SNR}}

\newcommand{\file}[1]{{\footnotesize\path{#1}}}

\theoremstyle{plain}
\newtheorem{theorem}{Theorem}[section]
\newtheorem{proposition}[theorem]{Proposition}
\newtheorem{lemma}[theorem]{Lemma}
\newtheorem{corollary}[theorem]{Corollary}
\theoremstyle{definition}

\theoremstyle{remark}

\usepackage[textsize=tiny]{todonotes}

\icmltitlerunning{Semantic Geometries of Data via Speciation Transitions in Diffusion Models}

\begin{document}

\twocolumn[
  \icmltitle{Semantic Geometries of Data via Speciation Transitions in Diffusion Models}



  \icmlsetsymbol{equal}{*}

  \begin{icmlauthorlist}
    \icmlauthor{Tatum Middleton}{jila}
    \icmlauthor{Mert Okyay}{ctqm}
    \icmlauthor{Yifan F. Zhang}{princeton}
    \icmlauthor{Xun Gao}{jila}
    \icmlauthor{Guangkuo Liu}{jila}
    
  \end{icmlauthorlist}

  \icmlaffiliation{jila}{JILA and Department of Physics, University of Colorado Boulder, Boulder, CO 80309, USA}
  \icmlaffiliation{ctqm}{CTQM, University of Colorado Boulder, Boulder, CO 80309, USA}
  \icmlaffiliation{princeton}{Department of Electrical and Computer Engineering, Princeton University, Princeton, NJ 08544, USA}

  \icmlcorrespondingauthor{Tatum Middleton}{tatum.middleton@colorado.edu}
  \icmlcorrespondingauthor{Guangkuo Liu}{guangkuo.liu@colorado.edu}

  \icmlkeywords{diffusion models, speciation, semantic geometry}

  \vskip 0.3in
]



\printAffiliationsAndNotice{}  

\begin{abstract}

    Recent studies of speciation transitions show that diffusion models commit to semantic classes within narrow noise windows. Motivated by this phenomenon, we define a ``semantic geometry'' among classes from pairwise forward--backward transitions, in which an image is noised and then denoised: similar classes exchange at low noise, dissimilar ones at high noise. We theoretically show that this semantic geometry is naturally connected to the spacetime Fisher--Rao metric of diffusion dynamics, a principled but costly-to-compute geometry of the denoising process. On CIFAR-10, semantic geometry yields a reproducible leading hierarchy that is not ultrametric: categories do not nest cleanly, and some classes lie close to several groups at once. This structure persists across disjoint training on data subsets, distinct model architectures and noise schedules, and even the purely memorizing empirical posterior. Our results position forward--backward transitions as an operational probe of the semantic structure of a data distribution, one that is robust against architecture choice and data scarcity.

\end{abstract}

\section{Introduction}

Diffusion models have become the standard paradigm for generative modeling of images and video~\citep{ho2020denoising,song2021score}, owing to their ability to produce coherent samples belonging to distinct categories---what we refer to broadly as \emph{semantic classes}. To understand the mechanisms behind this success, recent work has examined the inference-time dynamics of diffusion models, identifying narrow regimes in which reverse trajectories commit to semantic classes, known as \emph{speciation windows}~\citep{biroli2024dynamical,achilli2026speciation}. How do class transitions emerge in diffusion models where the denoisers operate in pixel space? Recent works have traced the connection to non-locality of semantic classes in pixel space~\citep{hu2025local,zhang2026concurrence,liu2026breakdownlocaldenoisingsemantic}. One type of nonlocality organises the semantic information hierarchically~\citep{sclocchi2025phase,sclocchi2025probing}, and is enough to guarantee existence of the speciation window assuming the same hierarchical structure across all classes. 
However, classes in real datasets may simultaneously possess similar hierarchical structures (e.g. two classes of animals may possess eyes and paws) while being dissimilar to other, semantically distinct classes, which might possess unrelated hierarchical structures (e.g., vehicles may have wheels and lights as opposed to eyes and paws). These differences, for example, may lead to multiple transition times occuring between classes of different hierarchical similarities. What signatures do these differences leave in the speciation transitions?

In this work, we study what pairwise speciation transitions reveal about the semantic structure learned by diffusion models, and we advance two central claims. First, $(i)$ pairwise speciation transitions occur at lower noise levels (later in reverse generation) for visually and semantically similar classes, such as \cls{cat} and \cls{dog}, and at higher noise levels (earlier in generation) for dissimilar classes, such as animals and vehicles; thus, transition times themselves order semantic similarity. Second, $(ii)$ this relative ordering across class pairs reflects an underlying \emph{semantic geometry} of the data distribution. We probe this geometry on CIFAR-10 via forward--backward experiments and show further that a far cheaper noise-conditioned classifier recovers the same structure without reverse sampling.

\begin{figure*}[t!]
 \centering
 \includegraphics[width=\textwidth,height=0.38\textheight,keepaspectratio]{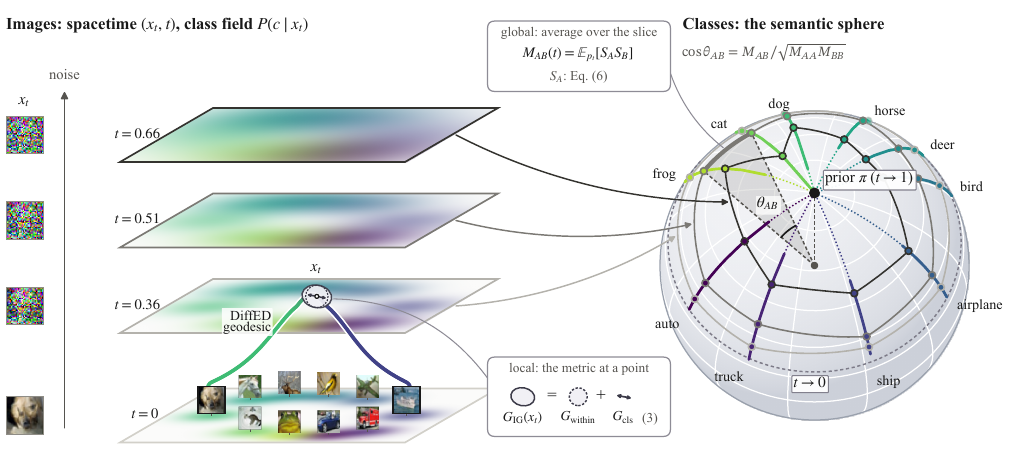}

 \caption{
  \textbf{Left:} schematic noise slices of image spacetime, colored by the class posterior
  $P(c\mid x_t,t)$. Pointwise, the denoiser's Fisher--Rao metric splits as $\Gig=\Gw+\Gc$. The curve is a DiffED
  geodesic between a \cls{dog} and a \cls{ship} in a Gaussian-class CIFAR-10 model, peaking at $t=0.38$, a height
  set by pixel distance.
  \textbf{Right:} averaging products of prior-normalized class posteriors over each noise slice gives the
  class-weight Fisher kernel $M(t)$. The normalized weight scores represent classes as unit vectors at
  pairwise angle $\theta_{AB}=\arccos e^{-D_{AB}}$. Solid tracks show measured angles
  from the prior pole, from the pooled forward--backward counts of the nine U-ViTs trained on disjoint thirds of   CIFAR-10. Classes begin mutually orthogonal at $t\to0$ (dashed) and converge
  onto the prior as noise grows; azimuths are a low-dimensional projection of the $9$D geometry (construction
  details in Appendix~\ref{app:fig-front}).}
 \label{fig:front}
\end{figure*}

To explain how transition times in a stochastic process encode geometry, we connect forward--backward measurements to the diffusion spacetime metric of \citet{karczewski2026spacetime, fisher_geometry_diffusion}, who equipped image--time space with a Fisher--Rao metric on denoising posteriors and found that probability-flow trajectories on ImageNet closely resembled geodesics. 
We show that their spacetime metric splits exactly into a within-class term and an inter-class term, $\Gig = \Gw + \Gc$. Crucially, both $\Gc$ and the forward--backward transition kernel are generated by the same class-posterior field $P(c\mid x_t, t)$ (Figure~\ref{fig:front}). We derive exact relations showing how the speciation times and the fixed-noise class distances track the integrated inter-class sensitivity captured by $\Gc$---summarizing how rapidly class boundaries blur with noise without needing to reconstruct the full pointwise metric. The same posterior link explains why a noise-conditioned classifier can recover these transitions without running expensive reverse sampling.

Using these probes on all 45 class pairs of CIFAR-10, we characterize the resulting semantic geometry and test intuitive expectations against it. The leading structure recovers a reproducible hierarchy that qualitatively mirrors broad human similarity judgments (separating vehicles from animals, pairing \cls{automobile} with \cls{truck} and \cls{cat} with \cls{dog}) while reflecting visual rather than taxonomic similarity at finer scales (grouping \cls{bird} with \cls{deer}, yet placing \cls{bird} closest among animals to \cls{airplane}). Directly testing the fixed-noise distance matrices, however, rules out a clock-like hierarchy: the geometry is \emph{not ultrametric}---excluding a uniformly-spaced tree---and departs from the shared tree even with free branch lengths, with reproducible cross-cutting similarities captured by a \emph{splits graph} (most prominently the vehicle reticulation \cls{automobile}+\cls{ship}+\cls{truck}), a generalization of a tree graph, representing compatible class groupings as single branches and conflicting groupings as rectangular boxes whose widths reflect how strongly each grouping is supported by the pairwise transition probabilities~\citep{bryant2004neighbor,huson2006application}. 

Finally, we test whether this semantic geometry is an artifact of a particular training set or model. Across nine U-ViT networks trained on three mutually exclusive thirds of CIFAR-10 and three pretrained architectures spanning variance-preserving and variance-exploding schedules (U-ViT, DDPM++, and NCSN++), the branching order and leading splits-graph structure remain invariant, even though reducing the training set shifts absolute crossing times earlier and leads to a small change in inter-class differences. Remarkably, the exact empirical posterior over the finite training set---which involves no neural network and can return only stored training images---recovers the same leading tree and reticulation. This stability across disjoint subsets and in a purely memorizing posterior suggests a two-scale picture of generalisation~\citep{gu2023memorization,kadkhodaie2024generalization}: models may robustly capture the inter-class semantic geometry of a dataset at sample sizes well below those required to generate novel images without memorization, a separation that can be tested directly by tracking both outcomes as dataset size grows. Our results suggest that diffusion dynamics act not merely as a image generator, but as an intrinsic geometric probe of natural data---uncovering a universal, model-free semantic architecture embedded in the distribution itself, independent of whether a model is able to generalize at the level of independent samples.

\section{Theory}

A key object of sampling with diffusion models is the denoising posterior density, $p(x_0\mid x_t, t)$, defined under the Gaussian forward process $p(x_t\mid x_0,t)=\mathcal{N}(x_t\mid \alpha_t x_0,\sigma_t^2 I)$ with signal-to-noise ratio $\snr_t=\alpha_t^2/\sigma_t^2$. By Bayes' rule, $p(x_0\mid x_t,t)\propto p(x_t\mid x_0,t)p(x_0)$. Tweedie's formula directly relates the conditional mean of this posterior to the score $\nabla_{x_t}\log p_t(x_t)$.

To extract class information from the denoising posterior, we introduce the class label $c\in\{1,\dots,K\}$ of $x_0$, with prior $\pi_c$. Because the forward noising process does not see the label, $c\to x_0\to x_t$ forms a Markov chain at every noise level $t$, so that $P(c\mid x_0,x_t,t)=P(c\mid x_0)$. The joint denoising posterior therefore factorizes as
\begin{equation}
    p(x_0,c\mid x_t,t)
    = p(x_0\mid x_t,t,c)\,P(c\mid x_t,t).
\end{equation}
Our central object of interest is the class-posterior field $P(c\mid x_t,t)$, which assigns a probability distribution over classes to each point $(x_t,t)$ in diffusion spacetime.

In what follows, Section~2.1 places the class geometry inside the diffusion spacetime metric; Section~2.2 shows that forward--backward (FB) experiments measure fixed-time averages of $P(c\mid x_t,t)$; Section~2.3 constructs the class dissimilarity $D$, the class-weight Fisher matrix $M$, and the local class metric $\Gc$ from this same field; and Section~2.4 links the averaged object $M$ to the pointwise metric $\Gc$. Throughout the exact derivations we assume exact samplers, exact labels, and unfiltered starting images, noting how trained networks and finite confidence filters depart from these assumptions.

\subsection{Traveling between classes on a spacetime geometry}

In their paper on the spacetime geometry of diffusion models,~\citet{karczewski2026spacetime} introduce a Fisher--Rao metric for diffusion models, allowing them to construct an information geometry $\Gig(x_t)\in\mathbb{R}^{(D+1)\times(D+1)}$ over spacetime points $(x_t,t)\in\mathbb{R}^D\times(0,T]$ based on the denoising posteriors $p(x_0\mid x_t,t)$, which efficiently finds geodesics between clean images. We aim to expand on their analysis to understand the geometry between classes.
We denote the spacetime gradient by $\nabla_{(x_t,t)}=(\nabla_{x_t}^{\top},\partial_t)^{\top}$. We treat $x_t$ and $t$ as independent coordinates, so $\partial_t$ is taken at fixed pixel values $x_t$. The spacetime information metric is defined as
\begin{multline}
    \Gig(x_t) = \E_{x_0\sim p(x_0\mid x_t,t)}\\
            \quad\big[\nabla_{(x_t,t)} \log p(x_0\mid x_t,t)\,\nabla_{(x_t,t)} \log p(x_0\mid x_t,t)^{\top}\big],
\end{multline}
and we show that it splits exactly into a within-class part and an inter-class part, $\Gig(x_t) = \Gw(x_t) + \Gc(x_t)$, where
\begin{multline}
    \Gw(x_t) = \E_{c\sim P(\cdot\mid x_t,t)}\E_{x_0\sim p(x_0\mid x_t,t,c)}\\
    \big[\nabla_{(x_t,t)} \log p(x_0\mid x_t,t,c)\,\nabla_{(x_t,t)} \log p(x_0\mid x_t,t,c)^{\top}\big]
\end{multline}
is the posterior-weighted average of the class-conditional Fisher metrics $\Gig^{(c)}(x_t)$, and
\begin{multline}
    \Gc(x_t) = \E_{c\sim P(\cdot\mid x_t,t)}\\
           \quad\big[\nabla_{(x_t,t)} \log P(c\mid x_t,t)\,\nabla_{(x_t,t)} \log P(c\mid x_t,t)^{\top}\big].
\end{multline}

The derivation is relegated to Appendix~\ref{app:metric-split}: it follows from the Markov chain $c\to x_0\to x_t$---which implies that the label adds no Fisher information beyond $x_0$, so $\nabla_{(x_t,t)}\log p(x_0,c\mid x_t,t)=\nabla_{(x_t,t)}\log p(x_0\mid x_t,t)$---together with the vanishing of the cross term. A related decomposition of the Fisher metric for a mixture prior appears in~\citep[Prop.~2]{fisher_geometry_diffusion}, which coincides with our split only when mixture components have disjoint supports. Crucially, $\Gc(x_t)$ is the only part of $\Gig(x_t)$ that a label read-out can see. We aim below to connect $\Gc$ to forward--backward experiments via the class-posterior field.

\subsection{Forward--backward experiments and the
class-posterior field}\label{sec:theory-fb}

A forward--backward (FB) experiment, detailed in Section~\ref{sec:experiments}, noises a clean image of class $A$, $x_0\sim p(x_0\mid A)$, forward in time via the Gaussian kernel of the diffusion noise schedule to obtain $x_t$, samples a new clean image $x_0'\sim p(x_0\mid x_t,t)$ via reverse denoising, and classifies this output. For an exact sampler, averaging over noised images drawn from clean class-$A$ starts yields
\begin{equation}
    P(B\mid A,t) = \E_{x_t\sim p_t(\cdot\mid A)}\!\big[P(B\mid x_t,t)\big],
\end{equation}
the probability of transitioning from the original class $A$ to class $B$ (including the self-transition $B=A$): the FB transition probability is simply the class posterior averaged over noised class-$A$ images. From these measured transition probabilities, we construct a per-level class distance that is symmetric between labels and cancels class priors and response biases
\begin{equation}
    D_{AB}(t) = -\frac{1}{2}\log\frac{P(B\mid A,t)\,P(A\mid B,t)}{P(A\mid A,t)\,P(B\mid B,t)}.
\end{equation}

In forward--backward experiments, an important quantity is the \emph{speciation time}, the noise level at which a diffusion model commits irreversibly to a specific semantic label along a generation path. As emphasized in previous work, there can be multiple speciation times along a single generation path, because the data contain hierarchical semantic structure and commitment to progressively finer branches occurs at distinct scales. To measure speciation times empirically, we define the raw speciation time $\tstar(A\to B)$ as the time at which the prior-normalized transition probability $\frac1{\pi_B}P(B\mid A,t)$ crosses a threshold $f$ (we take $f=0.5$, symmetrised over the two directions in our experiments).

\subsection{From the class posterior to class geometry}\label{sec:theory-D}

Following a similar principle to the image-space information geometry $\Gig$, we construct a Fisher metric on the space of class priors $\pi=(\pi_1,\dots,\pi_K)$ governing the noised mixture $p_t(x_t)=\sum_{c=1}^K \pi_c\,p_t(x_t\mid c)$, from which we define a $K\times K$ class-weight Fisher matrix $M(t)$. Define the \emph{weight score} of class $A$ as
\begin{equation}
\begin{aligned}
S_A^{\pi}(x_t,t)
&= \frac{\partial}{\partial\pi_A}\log p_t(x_t) \\
&= \frac{p_t(x_t\mid A)}{p_t(x_t)}
 = \frac{P(A\mid x_t,t)}{\pi_A}.
\end{aligned}
\end{equation}
The $(A,B)$ entry of $M(t)$ is the $L^2(p_t)$ Gram inner product of the weight scores:
\begin{equation}
\begin{aligned}
    M_{AB}(t) &= \E_{x_t\sim p_t}\!\big[S_A^{\pi}(x_t,t)\,S_B^{\pi}(x_t,t)\big] \\
              &= \frac{1}{\pi_A\pi_B}\E_{x_t\sim p_t}\!\big[P(A\mid x_t,t)\,P(B\mid x_t,t)\big].
\end{aligned}
\end{equation}
Because the class priors live on the probability simplex ($\sum_c \pi_c=1$), admissible perturbations $\pi + d\pi$ satisfy $\sum_A d\pi_A=0$; on such tangent vectors $v$, we have $v^{\top}M(t)v = \mathrm{Var}_{p_t}\!\left[\sum_A v_A S_A^{\pi}\right]$ (since $\E_{p_t}[S_A^{\pi}]=1$), so $M(t)$ acts as a $(K-1)\times(K-1)$ Fisher metric on the tangent space of the simplex.

As proven in Appendix~\ref{app:fb-fisher}, the FB transition kernel is directly proportional to $M(t)$:
\begin{equation}
    P(B\mid A,t) = \pi_B\,M_{AB}(t).
\end{equation}
Several structural properties follow immediately (Appendix~\ref{app:fb-fisher}): $M(t)$ is symmetric positive semidefinite, satisfies $\sum_B \pi_B M_{AB}(t)=1$ and detailed balance $\pi_A P(B\mid A,t)=\pi_B P(A\mid B,t)$, and is monotone in noise ($M(t')\preceq M(t)$ for $t'>t$), interpolating from $M_{AB}(0)=\delta_{AB}/\pi_A$ for separable classes to $M_{AB}(t)\to 1$ at pure noise. Moreover, for an exact sampler, the speciation time $\tstar(A\to B)$ simply solves the level crossing $M_{AB}(\tstar)=f$.

Substituting $P(B\mid A,t)=\pi_B M_{AB}(t)$ into the definition of $D_{AB}(t)$ eliminates the priors and reveals its geometric meaning:
\begin{equation}
\begin{aligned}
    D_{AB}(t) &= -\log\frac{M_{AB}(t)}{\sqrt{M_{AA}(t)\,M_{BB}(t)}} \\
              &= -\log\cos\theta_{AB}(t),
\end{aligned}
\end{equation}
where $\theta_{AB}(t)=\arccos\!\big(e^{-D_{AB}(t)}\big)$ is the angle between the weight scores $S_A^{\pi}$ and $S_B^{\pi}$ in $L^2(p_t)$. This distinction matters for geometry: $\theta_{AB}$ is a genuine metric on the classes, whereas $D_{AB}$ is a symmetric dissimilarity that need not satisfy the triangle inequality (and empirically violates it beyond noise in Section~\ref{sec:euclid}).

The same class-posterior field $P(c\mid x_t,t)$ also yields two equivalent expressions for the local spacetime class metric $\Gc(x_t,t)$ (derived in Appendix~\ref{app:gcls-forms}). Globally on spacetime, $\Gc$ is the pull-back of the round metric on a sphere of radius $2$ under the map
$(x_t,t)\mapsto\big(2\sqrt{P(c\mid x_t,t)}\big)_c$:
\begin{multline}
    \Gc(x_t,t) = 4\sum_{c=1}^{K}
    \nabla_{(x_t,t)}\sqrt{P(c\mid x_t,t)}\\
    {}\times
    \nabla_{(x_t,t)}\sqrt{P(c\mid x_t,t)}^{\top}.
\end{multline}

Restricting to the $D\times D$ pixel block $\Gc^{xx}(x_t)$ and applying Tweedie's formula gives
\begin{equation}
\begin{aligned}
\Gc^{xx}(x_t,t)
&= \frac{\alpha_t^2}{\sigma_t^4}
\sum_{c=1}^K P(c\mid x_t,t) \\
&\quad\times
\Delta_c(x_t,t)\Delta_c(x_t,t)^{\top}, \\
\Delta_c(x_t,t)
&= \E[x_0\mid x_t,t,c] - \E[x_0\mid x_t,t].
\end{aligned}
\end{equation}
where $\Delta_c(x_t)\in\mathbb{R}^D$ is the classifier-guidance direction of class $c$. Thus $M(t)$ (a global, image-averaged $K\times K$ matrix) and $\Gc(x_t)$ (a local, pointwise metric on spacetime) are built from the exact same field $P(c\mid x_t,t)$.

\subsection{Dual Gram structure: linking
\texorpdfstring{$M(t)$}{M(t)} and
\texorpdfstring{$\Gc(x_t,t)$}{Gcls(xt,t)}}

To connect the local spacetime metric $\Gc(x_t,t)$ to the global matrix $M(t)$, define the $K\times D$ matrix $W(x_t,t)$ whose $c$th row is
\begin{equation}
    W_{c,:}(x_t,t)
    = \sqrt{P(c\mid x_t,t)}\,\Delta_c(x_t,t)^{\top}.
\end{equation}
This matrix generates two dual Gram contractions:
\begin{equation}
    \Gc^{xx}(x_t,t)
    = \frac{\alpha_t^2}{\sigma_t^4}
    W(x_t,t)^{\top}W(x_t,t).
\end{equation}
\begin{multline}
  \frac{d}{d\,\snr_t}
  \big(\pi_A\pi_B\,M_{AB}(t)\big) \\
  = \E_{x_t\sim p_t}\!\Big[
  \sqrt{P(A\mid x_t,t)P(B\mid x_t,t)}\\
  {}\times
  \big(W(x_t,t)W(x_t,t)^{\top}\big)_{AB}
  \Big].
  \label{eq:dMdSNR}
\end{multline}
The first contraction sums over classes to produce the local class Fisher metric at a single spacetime point $(x_t,t)$. The second sums over pixels and averages over noisy images to govern how the global class Fisher kernel $M(t)$ evolves with noise (the logarithmic derivative $d/d\log\snr_t$ simply multiplies the right-hand side by $\snr_t$). Here, ``Fisher kernel'' refers to the Gram matrix of the weight scores in $L^2(p_t)$---a positive semidefinite kernel on classes---rather than the Fisher kernel between data points. The proof of~\eqref{eq:dMdSNR} is banished to Appendix~\ref{app:dual-gram}.

This dual Gram structure links a local Fisher metric to the noise evolution of a global Fisher kernel, subject to two important qualifications. First, although $W^{\top}W$ and $WW^{\top}$ share their nonzero spectrum at every spacetime point $(x_t,t)$, the bridge to $M(t)$ passes through the noise derivative $dM/d\,\snr_t$ and an expectation over $x_t$ weighted by $\sqrt{P_A P_B}$, not through $M(t)$ directly (recovering $M(t)$ requires integrating from pure noise, where $M(t=1) = 1$). Second, neither object determines the other locally. Because $M(t)$ averages over noisy images and integrates over noise, it cannot reconstruct the pointwise metric $\Gc(x_t)$. Conversely, at any single spacetime point $(x_t,t)$, $\Gc(x_t)$ forgets which classes pair up: any $K\times K$ orthogonal rotation $O$ fixing the vector $(\sqrt{P(c\mid x_t,t)})_c$ sends $W\mapsto OW$, preserving both the zero-sum constraint $\sum_c P(c\mid x_t,t)\Delta_c=0$ and $W^{\top}W$, while rotating $WW^{\top}\mapsto OWW^{\top}O^{\top}$ and scrambling class pairings for $K\ge 3$ (Appendix~\ref{app:forget}, where we also note that the full spacetime field $\Gc(x_t)$ still fixes $P(c\mid x_t,t)$ up to label permutation under analyticity and rank conditions). Likewise, the class component of any spacetime geodesic between cleanly labeled endpoints has a universal lower bound of $\pi$ independent of the class pair (Appendix~\ref{app:geodesics}). Consequently, the class hierarchy cannot be read from $\Gc$ at a point or from pure-label geodesic bounds; it is encoded in the noise-scale evolution of $M(t)$.

One scalar quantity is shared identically by both Gram matrices at every point: their trace, $\mathrm{tr}(W^{\top}W)=\mathrm{tr}(WW^{\top})=\sum_c P(c\mid x_t,t)\|\Delta_c(x_t)\|^2$. Working in rescaled coordinates $u=x_t/\alpha_t$ and $\nu=\sigma_t/\alpha_t=\snr_t^{-1/2}$, averaging this trace defines the \emph{class Fisher mass} per unit log-noise:
\begin{equation}
\begin{gathered}
\begin{aligned}
    m(\nu) &= -\frac{dI(c;x_t)}{d\log\nu} = \nu^2\,\E\!\big[\mathrm{tr}\,\Gc^{uu}\big] \\
           &= \E_{c,x_t}\!\Big[\big\|\epsilon(x_t,t,c)-\epsilon(x_t,t)\big\|^2\Big],
\end{aligned} \\[4pt]
    \int_{-\infty}^{\infty} m(\nu)\,d\log\nu = I(c;x_0) \le \log K,
\end{gathered}
\end{equation}
where $\epsilon(x_t,t,c)$ and $\epsilon(x_t,t)$ are the class-conditional and unconditional noise predictors (derived via the I--MMSE relation~\citep{guo2005mutual} in Appendix~\ref{app:fisher-mass}). The noise-prediction estimator on the right is due to Kong et al.~\citep{kong2024interpretable}; what is new here is identifying this information-loss rate with the mean trace of the class block of $\Gig$. Because $m(\nu)$ is a trace over classes, it locates where in noise class information is lost overall, but cannot by itself resolve which classes pair up.

Finally, we note an empirical sanity check of~\eqref{eq:dMdSNR} on CIFAR-10 (detailed in Appendix~\ref{app:dual-gram-check}). Testing the $dM/d\,\snr_t$ identity directly by comparing the noisy classifier's $\snr$ derivative against the Gram matrix of its own input-gradient guidance vectors gives agreement to roughly $10\%$ across the $45$ pairs over $t\in[0.30,0.80]$ (median ratio $0.91$); this confirms internal consistency of the classifier's posterior field, though not yet directly for the true data distribution.

\section{Experiments}\label{sec:experiments}

In this section, we utilise all ten CIFAR-10 classes \citep{krizhevsky2009learning} and all 45 class pairs.

\subsection{Defining the measured semantic geometry}\label{sec:define}

\subsubsection{Forward--backward experiments on CIFAR-10}\label{sec:fb}

Our experiment is motivated by, and uses, the forward--backward experiments that have been used to probe hierarchical structure in diffusion models \citep{sclocchi2025phase,sclocchi2025probing}; here we use them to obtain a semantic geometry. Outlining the procedure (Algorithm~\ref{alg:fb}): 
(1)~For each of the ten classes we take 256 CIFAR-10 test images that a ResNet-56 classifier \citep{he2016deep,chen2021cifarmodels} labels with confidence at least $0.99$. Every network starts from these same 2{,}560 images.
(2)~We noise each start along one forward trajectory of the variance-preserving process and record it at 35 times,
evenly spaced from $t=0.10$ to $t=0.97$.
(3)~We denoise each noisy image back to $t=0$ with the network's reverse process, twice, with independent reverse noise.
This gives 512 observed denoisings per class at every noise level.
(4)~We classify the denoised images with the same ResNet-56, and this completes the forward--backward experiment.

Changes in class label between image starts and denoised images tell us $P(B\mid A,t)$ and $P(A\mid A,t)$ as functions of time: the probability that an image of class $A$ leaves its class for $B$ during the round trip, or remains in its class. We find speciation times $\tstar(A\to B)$ as the points at which this turnover reaches a threshold $f$, which we choose to be $f=0.5$. Precisely, $\tstar$ is the first time at which $P(B\mid A,t)$ reaches half of $\pi_B$, the share of class $B$ among the outputs at full noise, so that $M_{AB}(\tstar)=f$ (Section~\ref{sec:theory-D}). The speciation time of a pair is the mean of its two directions. The closest pairs, such as \cls{cat}--\cls{dog}, have already crossed at $t=0.10$ in some networks; for those, the sweep gives only an upper bound on $\tstar$, and we read them from $D$.

From this, we construct
\begin{multline}\label{eq:D-measured}
  D_{AB}(t)=-\frac12\log\frac{P(B\mid A,t)\,P(A\mid B,t)}{P(A\mid A,t)\,P(B\mid B,t)}
\end{multline}
between every class pair at every noise level. To understand the hierarchical structure of the data~\citep{sclocchi2025probing} we construct distance matrices, average-linkage trees and splits graphs. While average-linkage trees do not capture the full learned semantic geometry of the dataset, they offer a clear, interpretable picture of how classes merge in time and noise. We also examine $\theta_{AB}=\arccos e^{-D_{AB}}$, the angle between two classes on the ``semantic sphere'' (Section~\ref{sec:theory-D}). Unlike $D$, $\theta$ is a metric, and it is the coordinate in which the classes form a Euclidean configuration (Section~\ref{sec:euclid}). We report every result in terms of both $D$ and $\theta$.

\begin{algorithm}[t]
  \caption{Forward--backward (FB) experiment for one network.}
  \label{alg:fb}
  \begin{algorithmic}
    \REQUIRE network; ResNet-56 labeller; 256 starts per class; levels $t_1<\dots<t_{35}$; $R=2$ replicas
    \FOR{each class $A$ and each start $x_0$ of class $A$}
      \STATE noise $x_0$ along one forward trajectory; keep $x_{t_\ell}$ for every level $\ell$
      \FOR{each level $\ell$ and replica $r=1,\dots,R$}
        \STATE $\hat x_0\leftarrow$ reverse process of the network from $(x_{t_\ell},t_\ell)$ to $t=0$
        \STATE $\hat c\leftarrow$ ResNet-56 label of $\hat x_0$;\quad $n_{A\hat c}(t_\ell)\leftarrow n_{A\hat c}(t_\ell)+1$
      \ENDFOR
    \ENDFOR
    \STATE $P(B\mid A,t_\ell)\leftarrow n_{AB}(t_\ell)/\textstyle\sum_C n_{AC}(t_\ell)$
    \STATE \textbf{return} $D_{AB}(t_\ell)$ by Eq.~\eqref{eq:D-measured}, $\theta_{AB}(t_\ell)$, and $\tstar(A\to B)$
  \end{algorithmic}
\end{algorithm}

\begin{figure}[h]
  \centering
  \includegraphics[width=\columnwidth]{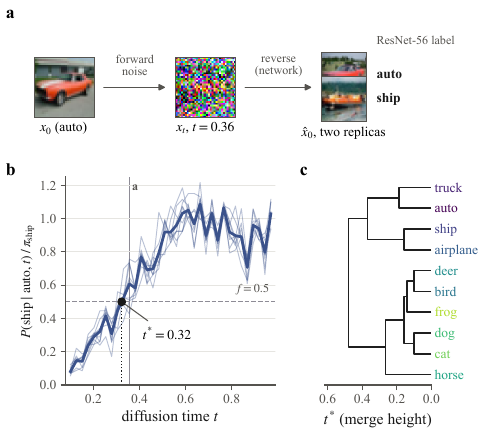}
  \caption{\textbf{Forward--backward protocol and speciation time.} Clean class-$A$ starts are forward-noised to
    time $t$, reverse-denoised, and classified to estimate $P(B\mid A,t)$. The speciation time $\tstar(A\to B)$ is
    marked where $P(B\mid A,t)/\pi_B$ crosses $f=0.5$, yielding the K10 hierarchy.}
  \label{fig:protocol}
\end{figure}

\begin{figure}[t!]
  \centering
  \includegraphics[width=\columnwidth,keepaspectratio]{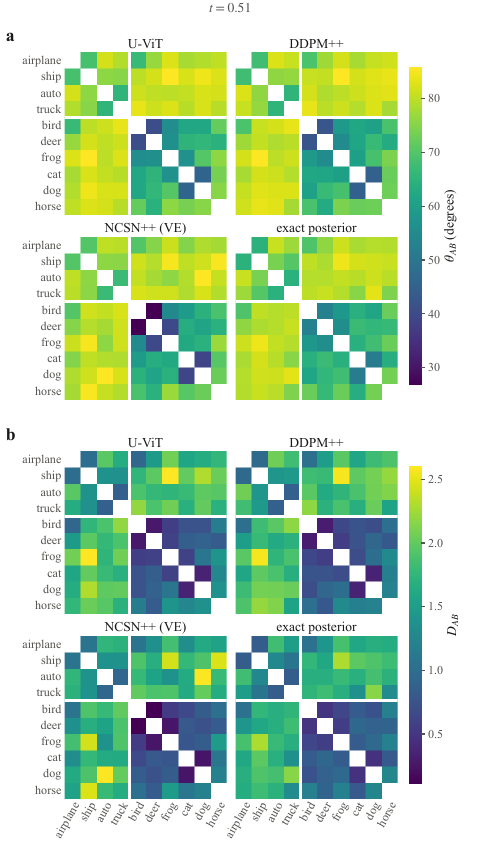}
  \caption{K10 distance matrices at $t=0.51$ in $\theta$ (top) and $D$ (bottom), for the three architectures and
    for the exact posterior of the training set, which uses no network. All four start from the same 256 test
    images per class and see the same forward noise. Classes are in the order of the speciation-time tree; the
    white line separates vehicles from animals. The three networks give the same matrix within resolution
    (Section~\ref{sec:arch}).}
  \label{fig:matrices}
\end{figure}

\paragraph{The K10 geometry.}
Figure~\ref{fig:matrices} shows the distance matrices at $t=0.51$, in the middle of the noise range where classes cross. The ten classes fall into vehicles and animals. Among the vehicles, \cls{airplane} pairs with \cls{ship} and \cls{automobile} with \cls{truck}. Among the animals, \cls{cat} pairs with \cls{dog} and \cls{bird} with \cls{deer}, \cls{frog} joins those two next, and \cls{horse} sits farthest out. The average-linkage tree of the speciation times, and of $D$ and $\theta$ up to $t\approx0.5$, is
\begin{equation}
  \begin{aligned}
    &((\cls{airplane},\cls{ship}),(\cls{auto},\cls{truck}))\\
    &\quad|\ (\cls{horse},((\cls{cat},\cls{dog}),(\cls{frog},(\cls{bird},\cls{deer})))).
  \end{aligned}
\end{equation}
While overall groupings match intuition, the subcategories in e.g. animals do not match the WordNet hierarchy \citep{miller1995wordnet}: \cls{deer} and \cls{horse} do not join \cls{cat} and \cls{dog} as mammals, and \cls{bird} joins \cls{deer}.

The matrix holds more than the tree. In $\theta$, in the full-data U-ViT at $t=0.51$, every vehicle is still between $67^\circ$ and $86^\circ$ from every animal, close to orthogonal, while the closest animals, \cls{bird} and \cls{deer}, are about $41^\circ$ apart. Two entries stand out against the tree. \cls{Airplane} is closer to \cls{bird} than to any other animal. And \cls{frog} is far from \cls{airplane} although both are close to \cls{bird}: $D(\cls{airplane},\cls{frog})$ is about twice $D(\cls{airplane},\cls{bird})$ and three times $D(\cls{bird},\cls{frog})$. Both features return in Sections~\ref{sec:ultra}--\ref{sec:euclid}.

\subsubsection{Efficient estimation of hierarchical structure with noisy classifiers}\label{sec:classifier}

We also present a way to estimate speciation times and the hierarchical structure of a dataset without forward--backward experiments. We train a 28-layer wide ResNet with widening factor 4 (\citealp{zagoruyko2016wide}), conditioned on the noise level through $\log\snr$, on pairs $(x_t,c)$, where $c$ is the class of the clean image behind the noisy image $x_t$. The classifier is trained to minimize the cross-entropy of its predicted class for noisy images.

Since cross-entropy is a strictly proper scoring rule, its population minimiser is the class posterior $P(c\mid x_t,t)$. We use the trained noise-conditioned classifier $q(c\mid x_t,t)$ to approximate this field. By the identity of Section~\ref{sec:theory-fb}, we therefore estimate the FB transition probabilities as
\begin{equation}
  P(B\mid A,t) \approx \E_{x_t\sim p_t(\cdot\mid A)} \big[q(B\mid x_t,t)\big].
\end{equation}
Using the classifier, One forward pass per noisy image provides estimates for all output classes, from which $D(t)$, $\theta(t)$ and $\tstar$, no trained denoiser needed.

\begin{figure*}[tbp]
  \centering
  \includegraphics[width=\textwidth,keepaspectratio]{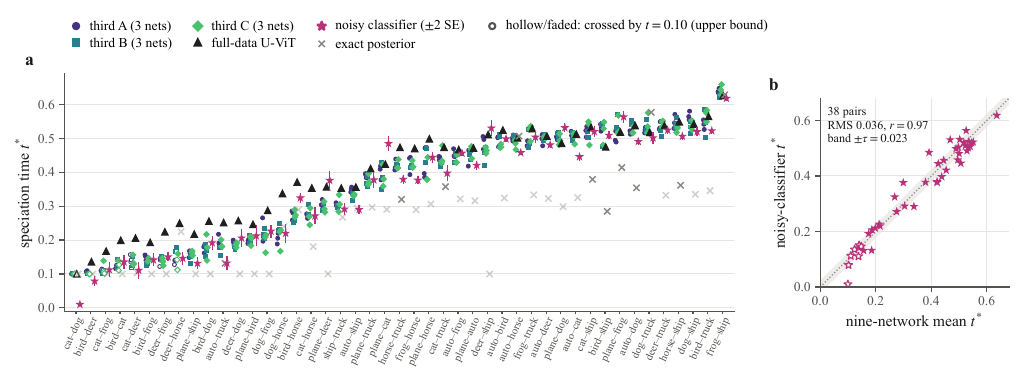}
  \caption{Speciation times $\tstar$ ($f=0.5$) for all 45 K10 pairs, ordered by the mean of the nine networks
    trained on disjoint thirds of CIFAR-10. (a)~Each third's three networks, the full-data U-ViT, the noisy
    classifier (no reverse sampling), and the exact posterior. Hollow markers have a direction that had already
    crossed at the first level, $t=0.10$. (b)~The noisy classifier against the nine-network mean.}
  \label{fig:crossing}
\end{figure*}

The noisy classifier is correct about the hierarchical structure of the data. Its speciation-time tree is the K10 tree above, identical to the tree of all three architectures and of every third-trained network, up to bootstrapping uncertainty (Figure~\ref{fig:crossing}). Its splits graph has, in $D$ and in $\theta$, the one box that all three architectures share (Section~\ref{sec:splits}), and it also carries each network's own smaller boxes. Its distance matrix has the same shape as the networks' within their own spread, in both coordinates. What it gets wrong is scale: it reads the classes as slightly closer than the networks do, with $D$ about 12--16\% smaller and $\theta$ 3--5\% smaller. Its speciation times are earlier than those of the full-data U-ViT, by about $0.04$ in $t$, although they match networks trained on a third of the data (Section~\ref{sec:thirds}).

The close pairs merge nearest to $t=0$, where the classifier is least accurate, so the accuracy of its crossing times improves as its accuracy near $t=0$ improves. The same classifier trained on a third of the images is about ten points less accurate at $t=0.10$, and it crosses about $0.04$ earlier (Appendix~\ref{app:classifier}). For speciation times, the noisy classifier recovers all 38 pairs that the third-trained networks resolve, with a typical error of $0.04$ in $t$. The other 7 pairs are the closest ones, all among the animals; they cross before $t=0.10$ in at least one network, so the networks do not time them. The classifier, which can be read at any noise level, places them at $t\approx0.08$--$0.15$, and \cls{cat}--\cls{dog} below $t=0.01$.

The classifier we use took about one hour to train and evaluate on a single RTX 4090. Including a first, weaker classifier that it replaced, the total was about 2.4 GPU-hours. One network's K10 forward--backward sweep needs 20--36 GPU-hours on the same GPU.

\subsection{Robustness of the semantic geometry}\label{sec:robust}

\subsubsection{Disjoint thirds of CIFAR-10}\label{sec:thirds}

We trained U-ViTs \citep{bao2023all} on CIFAR-10, each on a separate third of the training set (16{,}667 images): three networks with different seeds per third, nine in all. We trained for long enough that each network can see each of its images as often as the released full-data U-ViT sees each image of the full set, and kept every checkpoint. We analyse the checkpoint picked by a rule fixed before any sweep (the earliest one whose sample quality is within $0.01$ of the best), at which each image has been seen about 770 times, against 1{,}280 for the full-data model. All nine networks, and the full-data U-ViT, ran the forward--backward experiment on the same starts with the same noise.

We find that the hierarchy is preserved by every third of the dataset. All nine networks give the same speciation-time tree as the full-data U-ViT, up to bootstrapping uncertainty, and the same $D$ and $\theta$ trees up to $t\approx0.5$. Speciation times are preserved across thirds: networks trained on different thirds agree as well as networks trained on the same third with different seeds. The crossing times are again earlier than those of the full-data model, by about $0.03$ in $t$ on average and most visibly for the close animal pairs (Figure~\ref{fig:crossing}). The full-data model also trained longer, with a different recipe, so the networks alone cannot say whether this shift comes from the amount of data. The noisy classifier can: cutting its training data to a third moves its crossing times by about the same amount, while training it longer moves them the other way (Appendix~\ref{app:classifier}).

The distance matrices carry a small trace of the training images. Pooled over the nine networks, networks trained on different thirds are about 10\% farther apart in $D$ than networks trained on the same third, and the same holds for their splits graphs. The effect is weaker, but still present, in $\theta$. It is diffuse: no single pair of networks can be told apart from sweep noise, and it is not carried by one class. The splits that move are those joining close pairs (\cls{airplane}+\cls{bird}, \cls{cat}+\cls{dog}, \cls{deer}+\cls{frog}). The leading structure, the \cls{airplane}+\cls{ship} and vehicle splits and the \cls{auto}+\cls{ship}+\cls{truck} box of Section~\ref{sec:splits}, has the same weight in every third.

\subsubsection{Architecture and noise schedule}\label{sec:arch}

We followed the same forward--backward procedure with three different released 10-class networks: the transformer U-ViT \citep{bao2023all} and the convolutional U-Nets DDPM++ and NCSN++ \citep{song2021score}. They use two different noise schedules: variance preserving (VP) for U-ViT and DDPM++, and variance exploding (VE) for NCSN++. All three start from the same test images and see the same forward noise. NCSN++ runs its own VE sampler, with each VP noisy image mapped exactly onto the corresponding VE state.

We find that the semantic distances of the three architectures are the same in both $D$ and $\theta$, up to noise. At $t=0.51$ the three 45-entry distance matrices cannot be told apart, and their differences are the size expected from sweep noise alone (Figure~\ref{fig:matrices}). At some other levels of the crossing window, $D$ shows a few weak differences, mostly involving NCSN++, the one network that shares no reverse noise with the others; $\theta$ shows one (Appendix~\ref{app:arch}). This gives us the same data hierarchy tree: the speciation-time tree is identical in all three networks, and so are the $D$ and $\theta$ trees at $t=0.41$ and $0.51$. Repeating the experiment from each network's own generated images, rather than from shared test images, raises the overall scale of $D$ by 10--20\% for U-ViT and DDPM++, and otherwise changes the geometry no more than drawing a different set of start images does.

With these two findings, we conclude that the semantic geometry that we uncover with these diffusion models is indeed a property of CIFAR-10 that the models have learned indirectly during training, and that it can be recovered by examining speciation transitions during generation. The exact posterior of the training set, which involves no network, gives the same tree and the same leading box (Sections~\ref{sec:ultra}--\ref{sec:splits}). What the networks add is a small, shared stretch of the distances: at $t=0.51$, U-ViT and DDPM++ keep classes about 7\% farther apart in $D$ than the posterior does, and each network is closer to the other two than to the posterior.

\subsection{Properties of the geometry}\label{sec:properties}

\subsubsection{Not ultrametric}\label{sec:ultra}

We find that the measured geometry of CIFAR-10 is not ultrametric. A distance $d$ is ultrametric when every triple of classes satisfies $d(A,C)\le\max\{d(A,B),d(B,C)\}$, so that the two longest sides of every triangle are equal. Equivalently, the distances are those of a tree whose leaves are all equally far from the root: the classes separate level by level, on one clock. The merge heights of an average-linkage tree are ultrametric by construction, so a dendrogram cannot show whether the data are. We therefore test the matrices directly. For each of the 120 triples we take the gap between the longest and the middle side, sum these gaps, and compare the sum with what the closest ultrametric plus our measurement noise would give (Appendix~\ref{app:ultra}).

The full-data U-ViT rejects an ultrametric at $t=0.51$, in $D$ and in $\theta$. So do the mean of the nine third-trained networks, each third on its own, and the exact posterior of the training set. Each of them also rejects at every level of the crossing window that we can resolve. An ultrametric stays ultrametric under any increasing change of coordinate, so the agreement of $D$ and $\theta$ shows that the departure is not a property of the coordinate. The hierarchy is preserved, in the sense that every source gives the same tree, but its distances are not those of a tree with a clock.

The largest violation comes from \cls{airplane}, \cls{bird} and \cls{frog}. \cls{Bird} is close to both \cls{airplane} and \cls{frog}, but \cls{airplane} and \cls{frog} are far apart; in an ultrametric the two longest sides of this triangle would be equal. \cls{Airplane} is most often the class whose removal brings the geometry closest to an ultrametric, but removing no single class restores one. The departure is spread over the matrix.

\subsubsection{Splits graphs}\label{sec:splits}

\begin{figure}[t]
  \centering
  \includegraphics[width=\columnwidth]{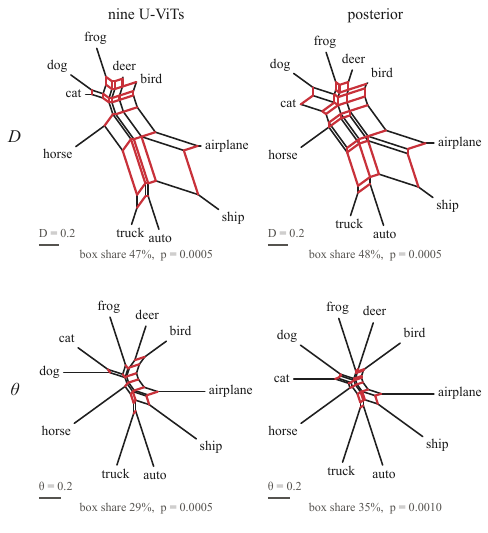}
  \caption{Splits graphs at $t=0.51$ in $D$ (top) and $\theta$ (bottom), for the mean of the nine third-trained U-ViTs
    (left) and the exact posterior (right). Red edges are boxes: splits that conflict with the K10 tree. Unlike a
    dendrogram, the graph is not ultrametric by construction.}
  \label{fig:splits}
\end{figure}

An average-linkage dendrogram is ultrametric by construction, so a tree drawn with merge heights shows a geometry the data reject. A splits graph \citep{bryant2004neighbor,huson2006application} shows instead where the distance matrix
conflicts with a tree. Each split divides the classes into two groups and has a weight. Splits that fit on one tree are drawn as a tree, and splits that conflict with it are drawn as boxes (Figure~\ref{fig:splits}). We fit the least-squares circular splits graph to each distance matrix at $t=0.51$.

The K10 matrix departs from the K10 tree even with free branch lengths. Every source we tested has boxes beyond what measurement noise would produce, in $D$ and in $\theta$ (Appendix~\ref{app:splits}). The leading box is the same everywhere: \cls{automobile}+\cls{ship}+\cls{truck} against the rest, at full bootstrap support in the full-data U-ViT, DDPM++, NCSN++, each disjoint third, the noisy classifier and the exact posterior. \cls{Ship} is about equally attached to \cls{airplane} and to the land vehicles, which the shared tree cannot show, so it appears as a box. In $\theta$ the nine-network mean shows a second box of about the same size: \cls{airplane} leans toward \cls{bird}. The smaller boxes, mostly \cls{frog} moving among the other animals, differ between networks and between thirds.

The $\theta$ splits graph also shows how much of the geometry is hierarchy at all. In $\theta$ the graph is nearly a star. At $t=0.51$ more than 80\% of the total split weight sits on the terminal edges, each of which separates one class
from all the others; the tree and its boxes share the remaining 14--18\%. In $D$ the shared part looks three to four times larger, because $D$ stretches large angles. The hierarchy is real and reproducible, but at the noise levels where
classes cross, most of what separates two classes belongs to each class alone. The shared part grows with noise as the classes merge.

\subsubsection{Comparison to Euclidean geometry}\label{sec:euclid}

In Section~\ref{sec:theory-D}, $\theta_{AB}$ is the angle between the weight scores of two classes. For an exact sampler the classes are then unit vectors, and $e^{-D}=\cos\theta$ is the matrix of their inner products. We test this, and ask how flat the geometry is, at every level of the crossing window (Appendix~\ref{app:euclid}).

In $\theta$ the measured geometry is Euclidean. The matrix $e^{-D}$ is positive semidefinite within resolution, as unit vectors require; $\theta$ obeys the triangle inequality everywhere; and the classes embed in flat space in every source we tested. $D$ itself is not Euclidean. Read as a plain distance it cannot be embedded in flat space at many levels from $t\approx0.41$ on, in the networks and in the posterior. In the exact posterior, and at one level in the networks, it even violates the triangle inequality: \cls{airplane}--\cls{frog} is longer than the path through \cls{bird}, the same triple that breaks the ultrametric. The cause is the transform $D=-\log\cos\theta$. At large noise $D\approx\theta^2/2$ behaves like a squared distance, and $\sqrt D$, like $\theta$, passes every test.

The configuration needs every dimension it has. Where classes cross, the ten classes span all nine dimensions available to them, and a flat map of $\theta$ in two dimensions shows only a third to a half of their spread. The dimension falls only at high noise, as classes merge. There is no low-dimensional semantic space at the noise levels where classes cross. At full dimension the data also cannot tell a flat configuration from one on a sphere: both fit.

\section{Conclusion}

We defined a semantic geometry of a dataset from the pairwise speciation times and forward--backward transition probabilities of diffusion models. The class posterior $P(c\mid x_t,t)$ generates both the forward--backward kernel, through the class-weight Fisher matrix $M(t)$, and the inter-class part $G_{\mathrm{cls}}$ of the spacetime Fisher--Rao metric of~\cite{karczewski2026spacetime}, which splits exactly into within-class and inter-class terms. The two are dual Gram contractions of one matrix of guidance vectors, but neither determines the other: the class hierarchy is not visible in $G_{\mathrm{cls}}$ at a point, only in how $M(t)$ evolves with noise.

On all 45 class pairs of CIFAR-10 this geometry has a reproducible leading hierarchy (vehicles against animals; airplane with ship, automobile with truck, cat with dog, bird with deer) that follows visual rather than taxonomic similarity. It is not ultrametric, in $D$ and in $\theta$, and it is not a tree even with free branch lengths. The leading structure is the same in three architectures across VP and VE schedules, in nine networks trained on disjoint thirds of the data, and in the exact posterior of the training set, which uses no network. We interpret it as a property of CIFAR-10 that the networks learn, not of any one network. The finer structure does depend on the model: networks trained on different thirds are about 10\% farther apart in $D$ than networks sharing a third, and U-ViT and DDPM++ keep classes about 7\% farther apart than the exact posterior. Whether these fine structure effects depend on model architecture or just training has not been examined. Because a purely memorizing posterior already reproduces the geometry, learning it does not require sample-level generalization. Finally, because the forward--backward kernel is a class posterior averaged over noised images, a noise-conditioned classifier recovers the same tree and leading box in about one GPU-hour, against 20--36 GPU-hours for one network's sweep, with no reverse sampling and no diffusion model.


\bibliography{refs_final}
\bibliographystyle{icml2027}

\newpage
\appendix
\onecolumn
\section{Construction of Figure~\ref{fig:front}}\label{app:fig-front}

\paragraph{Left panel: noise slices.}
Image space cannot be drawn, so each noise slice is a schematic plane. The field on a slice is computed for ten
isotropic Gaussian classes whose means sit on a ring, in the same circular order as the classes on the sphere of the
right panel and spaced for legibility. The colour is the class posterior $P(c\mid x_t,t)$ mixed over the class colours,
and the opacity is the noised density $p_t(x_t)$, so the lowest slice shows ten separate islands that blur into one
cloud as noise grows. The thumbnails are confident CIFAR-10 test starts of the K10 sweeps. The side bar shows the
geodesic's dog image forward-noised to the noise level of each slice (VP schedule, one fixed noise draw).

\paragraph{The geodesic.}
The curve is a DiffED geodesic in the sense of \citet{karczewski2026spacetime}: the curve of least Fisher--Rao energy
under $\Gig$ between two clean images, here a dog and a ship generated by the released U-ViT. It is computed in a
Gaussian-class model of CIFAR-10 with no network: ten classes with equal priors, each replaced by the Gaussian with
that class's own training-set mean and covariance. In this model the denoising posterior is a Gaussian mixture, so its
expectation parameters and $P(c\mid x_t,t)$ are exact. As in \citet{karczewski2026spacetime}, the endpoints are anchored
at $t_{\min}=0.108$ ($\log\snr=2$), because the length diverges as $t\to0$. The curve is a sine series with fixed
endpoints (8 modes in image space and 8 in $\log$ noise), minimised with Adam on 64 points and evaluated in float64 on
512 points.

What the figure takes from this computation is the curve's noise profile (its height) and the class posterior along it
(its colour). Its course across the slice is schematic: a straight line between the two islands. The short end
pieces between $t_{\min}$ and the clean images at $t=0$ are drawn, not computed. The curve peaks at $t=0.375$, where the
model's class posterior switches from \cls{dog} to \cls{ship}. Over all 120 between-class geodesics of the same
experiment (eight image pairs for each pair of six classes), the apex lies at $t=0.38\pm0.07$. Its height follows the
pixel distance between the two endpoints (Spearman $0.95$), and it does not follow the speciation time of the class
pair (Spearman $\rho=-0.10$ over the 15 class pairs, 95\% interval $[-0.31,0.30]$). This is the sense in which the
caption says that the height is set by pixel distance.

\paragraph{The metric glyph.}
The glyph on the geodesic draws $\Gig=\Gw+\Gc$ as ellipse $=$ disc $+$ needle, at one point just past the label flip
($t=0.37$, $P(\cls{ship})=0.74$, $P(\cls{dog})=0.15$). Both metrics are computed in the same Gaussian-class model and
restricted to the plane of the drawing, spanned by the straight course from the dog image to the ship image and by
the noise axis. The needle is the leading eigenvector of $\Gc$ in that plane, $11^\circ$ from the drawn course. Along
the needle $\Gc$ is $44\%$ of $\Gig$, which sets the ellipse's stretch: lengths go as the square root of each quadratic
form, so ellipse$^2=$ disc$^2+$ needle$^2$ along the needle. At the flip itself $\Gc$ is $57\%$ of $\Gig$; wherever one
class holds ($P>0.97$), $\Gc$ is at most $5\%$ of $\Gig$ in any direction of this plane.

\paragraph{Right panel: the class sphere.}
For each of the 35 noise levels, the forward--backward counts of the nine third-trained U-ViTs
(Section~\ref{sec:thirds}) are summed over the networks. They give $\cos\theta_{AB}=e^{-D_{AB}}$ with the estimator of
Appendix~\ref{app:experiments} (pseudocount $\tfrac12$). The weight scores of Section~\ref{sec:theory-D} satisfy
$\langle S_A^{\pi},1\rangle=\E_{p_t}[S_A^{\pi}]=1$ in $L^2(p_t)$, and the constant function $1$ has unit norm. So the
angle between $S_A^{\pi}$ and the constant function, the ``prior pole'', is
\begin{equation}
  \varphi_A(t)=\arccos\frac{1}{\sqrt{M_{AA}(t)}}=\arccos\sqrt{\frac{\pi_A}{P(A\mid A,t)}},
\end{equation}
with $\pi$ the stationary distribution of the measured forward--backward chain. Each class is drawn at its measured
$\varphi_A(t)$ for $t=0.10$--$0.71$ (solid). Above $t=0.71$ the polar angle is noise-limited, and the track is continued
to the pole as a dotted line. At $t\to0$, $M_{AA}=1/\pi_A$ for separable classes (Appendix~\ref{app:fb-fisher}), so the
classes are mutually orthogonal and sit at $\arccos\sqrt{\pi_A}\approx72^\circ$ from the pole (dashed).

The normalised weight scores are unit vectors in the span of $\{S_c^{\pi}\}$, which contains the pole because
$\sum_c\pi_cS_c^{\pi}=1$. A faithful picture therefore needs up to $K-1=9$ dimensions around the pole. The drawing keeps
the measured polar angles exactly and gives each class one azimuth. The azimuths are fitted once, at $t=0.51$, by least
squares of the drawn great-circle angles against the measured $\theta$ (started from classical multidimensional scaling
of the components orthogonal to the pole), and held fixed at every other level. The drawn angles follow the measured
ones with $r=0.65$, $0.69$ and $0.75$ at the three rings, $t=0.36$, $0.51$ and $0.66$, which join neighbouring classes at
the noise levels of the three slices. The reading rule, fixed before drawing, was to show the azimuths only if $r\ge0.5$
at every ring.

\makeatletter
\@ifundefined{proposition}{\newtheorem{proposition}{Proposition}[section]}{}
\@ifundefined{lemma}{\newtheorem{lemma}[proposition]{Lemma}}{}
\@ifundefined{corollary}{\newtheorem{corollary}[proposition]{Corollary}}{}
\@ifundefined{proof}{\newenvironment{proof}[1][Proof]{\par\noindent\textit{#1.}\ }{\hfill$\square$\par\medskip}}{}

\section{Proofs and checks for the theory}\label{app:theory}

In the spacetime metric derivations, $\nabla$ without
a subscript denotes the spacetime gradient
$\nabla_{(x_t,t)}$, with the temporal derivative taken
at fixed spatial coordinates $x_t$.
The exact statements make the assumptions of the main text: an exact sampler, exact labels
$P(c\mid x_0)$ on clean images, and unfiltered starting images. We take $t>0$, where every noised density is smooth and
positive, and clean pixels in a bounded range, which makes every differentiation under an integral and every
integration by parts below legitimate.

\subsection{The split $\Gig=\Gw+\Gc$}\label{app:metric-split}

\begin{lemma}[The label adds no Fisher information]\label{lem:joint-score}
Because $c\to x_0\to x_t$ is a Markov chain, $P(c\mid x_0,x_t,t)=P(c\mid x_0)$. Hence, wherever
$p(x_0,c\mid x_t,t)>0$,
\begin{equation}
\begin{gathered}
  \nabla\log p(x_0,c\mid x_t,t)=\nabla\log p(x_0\mid x_t,t),\\
  \Gig(x_t)=\E_{(x_0,c)\sim p(x_0,c\mid x_t,t)}\big[\nabla\log p(x_0,c\mid x_t,t)\,\nabla\log p(x_0,c\mid x_t,t)^{\top}\big].
\end{gathered}
\end{equation}
\end{lemma}
\begin{proof}
$\log p(x_0,c\mid x_t,t)=\log p(x_0\mid x_t,t)+\log P(c\mid x_0)$, and the second term does not depend on $(x_t,t)$.
\end{proof}

\begin{proposition}[Exact split]\label{prop:split}
$\Gig(x_t)=\Gw(x_t)+\Gc(x_t)$, with $\Gw$ and $\Gc$ as defined in the main text.
\end{proposition}
\begin{proof}
Factorise $p(x_0,c\mid x_t,t)=p(x_0\mid x_t,t,c)\,P(c\mid x_t,t)$ and write the joint score as $a+b$, with the
within-class score $a=\nabla\log p(x_0\mid x_t,t,c)$ and the class score $b=\nabla\log P(c\mid x_t,t)$. By
Lemma~\ref{lem:joint-score},
\begin{equation}
  \Gig=\E\big[(a+b)(a+b)^{\top}\big]=\E[aa^{\top}]+\E[bb^{\top}]+\E[ab^{\top}]+\E[ba^{\top}],
\end{equation}
with the expectation over $c\sim P(\cdot\mid x_t,t)$ and then $x_0\sim p(x_0\mid x_t,t,c)$. The first term is $\Gw$. The class
score does not depend on $x_0$, so the second term is $\E_{c}[bb^{\top}]=\Gc$. For the cross terms, the within-class
score has zero mean for every $c$:
\begin{equation}
  \E_{x_0\sim p(x_0\mid x_t,t,c)}[a]=\int\nabla p(x_0\mid x_t,t,c)\,dx_0=\nabla\!\int p(x_0\mid x_t,t,c)\,dx_0=\nabla1=0,
\end{equation}
so $\E[ab^{\top}]=\E_c\big[\E[a\mid c]\,b^{\top}\big]=0$, and likewise $\E[ba^{\top}]=0$.
\end{proof}

Both parts are positive semidefinite, so $\Gig\succeq\Gc$ and $\Gig\succeq\Gw$. The measure in $\Gw$ is the joint one:
$\Gw$ is the $P(c\mid x_t,t)$-weighted average of the class-conditional metrics
$\Gig^{(c)}=\E_{x_0\sim p(x_0\mid x_t,t,c)}[aa^{\top}]$, each the metric of \citet{karczewski2026spacetime} for the
denoising family of one class.

\subsection{The forward--backward kernel is a Fisher matrix}\label{app:fb-fisher}

\paragraph{The kernel as an average of the class posterior.} In a forward--backward run, $x_0\sim p(x_0\mid A)$,
$x_t\sim\mathcal N(\alpha_tx_0,\sigma_t^2I)$, the exact sampler draws $x_0^{\prime}\sim p(x_0^{\prime}\mid x_t)$, and the
label of the output is $B$ with probability $P(B\mid x_0^{\prime})$. The forward noise does not see the label, so the
noised start has density $p_t(x_t\mid A)$. By the Markov chain,
$\E_{x_0^{\prime}\sim p(\cdot\mid x_t)}\big[P(B\mid x_0^{\prime})\big]=P(B\mid x_t,t)$. Hence
$P(B\mid A,t)=\E_{x_t\sim p_t(\cdot\mid A)}\big[P(B\mid x_t,t)\big]$, the identity of Section~\ref{sec:theory-fb}.

\begin{proposition}[FB kernel $=$ prior $\times$ Fisher matrix]\label{prop:fb-fisher}
$P(B\mid A,t)=\pi_B\,M_{AB}(t)$.
\end{proposition}
\begin{proof}
By Bayes' rule $p_t(x_t\mid A)=p_t(x_t)\,P(A\mid x_t,t)/\pi_A$. So
\[
  P(B\mid A,t)=\int p_t(x_t)\,\frac{P(A\mid x_t,t)}{\pi_A}\,P(B\mid x_t,t)\,dx_t
  =\pi_B\,\frac{\E_{p_t}\big[P(A\mid x_t,t)P(B\mid x_t,t)\big]}{\pi_A\pi_B}=\pi_B\,M_{AB}(t).
\]
\end{proof}

\begin{corollary}[Structure of $M$]\label{cor:M}
The matrix $M(t)$ has the following properties.
\begin{enumerate}[label=(\roman*),leftmargin=2.4em]
\item $M(t)$ is symmetric and positive semidefinite.
\item $\sum_B\pi_BM_{AB}(t)=1$ for every $A$.
\item Detailed balance: $\pi_AP(B\mid A,t)=\pi_BP(A\mid B,t)$.
\item Monotone in noise: $M(t^{\prime})\preceq M(t)$ for $t^{\prime}>t$.
\item For separable classes $M_{AB}(0)=\delta_{AB}/\pi_A$, and $M_{AB}(t)\to1$ for all $A,B$ at pure noise.
\item For an exact sampler, $\tstar(A\to B)$ solves $M_{AB}(\tstar)=f$, so $\tstar(A\to B)=\tstar(B\to A)$.
\end{enumerate}
\end{corollary}
\begin{proof}
(i) $M$ is the Gram matrix of the weight scores in $L^2(p_t)$: $v^{\top}Mv=\E_{p_t}\big[(\sum_Av_AS_A^{\pi})^2\big]\ge0$.

(ii) $\sum_B\pi_BS_B^{\pi}=\sum_BP(B\mid x_t,t)=1$, so $\sum_B\pi_BM_{AB}=\E_{p_t}[S_A^{\pi}]=\int p_t(x_t\mid A)\,dx_t=1$.

(iii) $\pi_AP(B\mid A,t)=\pi_A\pi_BM_{AB}$, which is symmetric in $A$ and $B$ by (i).

(iv) The forward process is Markov and does not see the label: $x_{t^{\prime}}$ given $x_t$ has a Gaussian density
$k(x_{t^{\prime}}\mid x_t)$ that is the same for every class, so $p_{t^{\prime}}(\cdot\mid A)=\int k(\cdot\mid x_t)\,
p_t(x_t\mid A)\,dx_t$. Writing $S_A^{(t)}$ for the weight score at time $t$,
\[
  S_A^{(t^{\prime})}(y)=\frac{\int k(y\mid x)\,p_t(x\mid A)\,dx}{\int k(y\mid x)\,p_t(x)\,dx}
  =\frac{\int S_A^{(t)}(x)\,p_t(x)\,k(y\mid x)\,dx}{p_{t^{\prime}}(y)}
  =\E\big[S_A^{(t)}(x_t)\,\big|\,x_{t^{\prime}}=y\big].
\]
Conditional expectation is a contraction in $L^2$, so for every $v\in\mathbb R^K$
\[
  v^{\top}M(t^{\prime})v=\E\Big[\Big(\E\big[\textstyle\sum_Av_AS_A^{(t)}(x_t)\,\big|\,x_{t^{\prime}}\big]\Big)^2\Big]
  \le\E\Big[\Big(\textstyle\sum_Av_AS_A^{(t)}(x_t)\Big)^2\Big]=v^{\top}M(t)v .
\]
This is the data-processing inequality for the Fisher information about the class weights.

(v) For separable classes $P(A\mid x_0)P(B\mid x_0)=\delta_{AB}P(A\mid x_0)$, and $\E[P(A\mid x_0)]=\pi_A$, so
$M_{AB}(0)=\delta_{AB}\pi_A/\pi_A^2=\delta_{AB}/\pi_A$. At pure noise every noised class density tends to the same
Gaussian, so $P(c\mid x_t,t)\to\pi_c$ and $M_{AB}\to1$.

(vi) $P(B\mid A,t)/\pi_B=M_{AB}(t)$ by Proposition~\ref{prop:fb-fisher}, and $M$ is symmetric.
\end{proof}

Two remarks on (iv) and (vi). The order in (iv) is a matrix order; it does not make every off-diagonal entry
monotone. With $K\ge3$ the entry of a close pair can overshoot: in a four-class toy with point classes, $M_{AB}$ of the
close pair rises to about $1.6$ before falling back to $1$. This is one reason $\tstar$ is defined as the first crossing.
In measured data the two directions of a pair differ through sampler error, label error, the error in the prior
$\pi_B$ used to normalise, and the confidence filter on the starts. With filtered starts the kernel is the average of
$P(B\mid x_t,t)$ over the noised filtered starts of class $A$, which is no longer $\pi_B$ times a symmetric matrix; for a
trained network the reverse run reads the network's own class posterior in place of $P(c\mid x_t,t)$.

\subsection{Two forms of $\Gc$}\label{app:gcls-forms}

\paragraph{Sphere form.} Let $f(x_t,t)=\big(\sqrt{P_1},\dots,\sqrt{P_K}\big)$. Since $\sum_cP_c=1$, $f$ maps spacetime
into the unit sphere $S^{K-1}\subset\mathbb R^K$, inside the non-negative orthant. From
$\nabla\sqrt{P_c}=\tfrac12\sqrt{P_c}\,\nabla\log P_c$,
\[
  4\sum_{c=1}^K\nabla\sqrt{P_c}\,\nabla\sqrt{P_c}^{\top}=\sum_cP_c\,\nabla\log P_c\,\nabla\log P_c^{\top}=\Gc .
\]
So $\Gc=4\,(\nabla f)^{\top}(\nabla f)$, the pull-back under $f$ of the round metric of the sphere of radius 2. The sum
over $c$ is unweighted; the posterior weight of the definition of $\Gc$ is absorbed by the square roots.

\paragraph{Pixel block via Tweedie's formula.} Tweedie's formula gives
$\nabla_{x_t}\log p_t(x_t)=\big(\alpha_t\E[x_0\mid x_t,t]-x_t\big)/\sigma_t^2$, and the same with the class,
$\nabla_{x_t}\log p_t(x_t\mid c)=\big(\alpha_t\E[x_0\mid x_t,t,c]-x_t\big)/\sigma_t^2$. With
$\log P_c=\log\pi_c+\log p_t(x_t\mid c)-\log p_t(x_t)$,
\[
\begin{aligned}
  \nabla_{x_t}\log P_c &= \frac{\alpha_t}{\sigma_t^2}\,\Delta_c(x_t),\\
  \Gc^{xx}(x_t) &= \sum_cP_c\,\nabla_{x_t}\log P_c\,\nabla_{x_t}\log P_c^{\top}\\
  &= \frac{\alpha_t^2}{\sigma_t^4}\sum_cP_c\,\Delta_c\Delta_c^{\top}\\
  &= \frac{\alpha_t^2}{\sigma_t^4}\,\E_{c\sim P(\cdot\mid x_t,t)}\big[\Delta_c\Delta_c^{\top}\big].
\end{aligned}
\]
The posterior weight appears once. By the law of total expectation $\sum_cP_c\Delta_c=0$, so $\Gc^{xx}$ has rank at
most $K-1$.

\subsection{The noise derivative of $M$}\label{app:dual-gram}

With the rows of $W$ equal to $\sqrt{P_c}\,\Delta_c^{\top}$, the pixel-space Gram matrix is
$W^{\top}W=\sum_cP_c\Delta_c\Delta_c^{\top}=(\sigma_t^4/\alpha_t^2)\,\Gc^{xx}$ by Appendix~\ref{app:gcls-forms}. This
section proves the class-space identity~\eqref{eq:dMdSNR}.

\begin{proposition}[Noise derivative of $M$]\label{prop:dM}
\[
  \frac{d}{d\,\snr_t}\big(\pi_A\pi_BM_{AB}(t)\big)=\E_{x_t\sim p_t}\big[P_AP_B\,\Delta_A\cdot\Delta_B\big]
  =\E_{x_t\sim p_t}\Big[\sqrt{P_AP_B}\,\big(WW^{\top}\big)_{AB}\Big].
\]
\end{proposition}

\begin{proof}
\emph{Step 1: coordinates in which noising is pure diffusion.} Set $u=x_t/\alpha_t=x_0+\nu\varepsilon$ with
$\nu^2=\sigma_t^2/\alpha_t^2=1/\snr_t$ and $\varepsilon\sim\mathcal N(0,I)$. In $u$ the signal stays fixed and only noise
is added, so every density is a Gaussian blur of a clean one:
$p_\nu(u\mid c)=\int p(x_0\mid c)\,\mathcal N(u;x_0,\nu^2I)\,dx_0$ and $p_\nu=\sum_c\pi_cp_\nu(\cdot\mid c)$. The change of
variables gives $p_t(x_t\mid c)=\alpha_t^{-D}p_\nu(x_t/\alpha_t\mid c)$ for every class and for the mixture, so the factor
$\alpha_t^{-D}$ cancels in $P(c\mid\cdot)$, in $S_A^{\pi}$ and in $M_{AB}$. We work in $u$ and write $p_A=p_\nu(\cdot\mid A)$,
$p=p_\nu$ and $g_A=p_A/p=S_A^{\pi}$.

\emph{Step 2: the heat equation.} The kernel $K_v(u)=(2\pi v)^{-D/2}e^{-\lVert u\rVert^2/2v}$ satisfies
$\partial_vK_v=K_v\big(\lVert u\rVert^2/2v^2-D/2v\big)=\tfrac12\nabla_u^2K_v$. Differentiating under the integral (allowed
for $\nu>0$ and bounded pixels),
\[
  \frac{\partial p_A}{\partial\nu^2}=\tfrac12\nabla_u^2p_A\quad\text{for every class, and so}\quad
  \frac{\partial p}{\partial\nu^2}=\tfrac12\nabla_u^2p .
\]

\emph{Step 3: $M$ as an integral.} $M_{AB}=\E_{u\sim p}[g_Ag_B]=\int p_A\,p_B/p\;du$. It is finite: $p\ge\pi_Ap_A$, so
$g_A\le1/\pi_A$ and the integrand is at most $p_B/\pi_A$.

\emph{Step 4: differentiate and integrate by parts.} Write a dot for $\partial/\partial\nu^2$. By the quotient rule and
Step 2,
\[
  \dot M_{AB}=\int\big(\dot p_A\,g_B+\dot p_B\,g_A-\dot p\,g_Ag_B\big)\,du
  =\frac12\int\big(\nabla^2p_A\,g_B+\nabla^2p_B\,g_A-\nabla^2p\,g_Ag_B\big)\,du .
\]
Integrate by parts once. The surface terms vanish: the blurred densities and their gradients decay like
$e^{-\lVert u\rVert^2/2\nu^2}$, while $g_A$ is bounded and $\nabla g_A=g_A\Delta_A/\nu^2$ (Step 5) is bounded. Then
\[
  \dot M_{AB}=-\frac12\int\big(\nabla p_A\cdot\nabla g_B+\nabla p_B\cdot\nabla g_A-\nabla p\cdot\nabla(g_Ag_B)\big)\,du .
\]
Substitute $\nabla p_A=g_A\nabla p+p\nabla g_A$ and the same for $B$. Every term containing $\nabla p$ cancels, the
bracket reduces to $2p\,\nabla g_A\cdot\nabla g_B$, and
\[
  \frac{dM_{AB}}{d\nu^2}=-\int p\;\nabla_ug_A\cdot\nabla_ug_B\;du .
\]

\emph{Step 5: the guidance direction.} $\nabla_ug_A=g_A\,\nabla_u\log g_A=g_A\big(\nabla_u\log p_\nu(u\mid A)-\nabla_u
\log p_\nu(u)\big)$. Tweedie's formula in $u$, $\nabla_u\log p_\nu(u)=(\E[x_0\mid u]-u)/\nu^2$ and the same with the class,
gives $\nabla_u\log g_A=\Delta_A/\nu^2$; $\Delta_A$ is the same vector in $u$ and in $x_t$, since $u$ and $x_t$
determine each other. Hence
\[
  \frac{dM_{AB}}{d\nu^2}=-\frac{1}{\nu^4}\,\E_{p_t}\big[S_A^{\pi}S_B^{\pi}\,\Delta_A\cdot\Delta_B\big].
\]
Finally $d\nu^2/d\snr_t=-\nu^4$, so $dM_{AB}/d\snr_t=\E_{p_t}[S_A^{\pi}S_B^{\pi}\,\Delta_A\cdot\Delta_B]$. Multiplying by
$\pi_A\pi_B$ and using $\pi_AS_A^{\pi}=P_A$ gives the first form, and $(WW^{\top})_{AB}=\sqrt{P_AP_B}\,\Delta_A\cdot
\Delta_B$ gives the second.
\end{proof}

\paragraph{Integrated form.} At pure noise ($\snr_t=0$) $M\equiv1$ (Corollary~\ref{cor:M}(v)). Integrating up to
$\snr_t$,
\[
  M_{AB}(t)=1+\frac{1}{\pi_A\pi_B}\int_0^{\snr_t}\E\big[P_AP_B\,\Delta_A\cdot\Delta_B\big]_{\rho}\,d\rho ,
\]
with the expectation taken at the noise level whose SNR is $\rho$. For two separable classes the off-diagonal entry
goes from $1$ at pure noise to $0$ at $t=0$, so $\int_0^{\infty}\E[P_AP_B\,\Delta_A\cdot\Delta_B]_\rho\,d\rho=-\pi_A\pi_B<0$:
averaged over noise, where two classes are confused their guidance directions point away from each other. The diagonal
entries grow with $\snr$, from $1$ to $1/\pi_A$.

\paragraph{Exact check.} The identity was checked by Monte Carlo on a toy with an exact posterior: three classes of four
point masses each in $\mathbb R^3$, $\snr\in\{0.3,1,3\}$, $4\times10^5$ samples. All entries agree within $|z|\le2.21$.

\subsection{$\Gc$ at a point forgets which classes pair up}\label{app:forget}

Let $s=(\sqrt{P_1},\dots,\sqrt{P_K})^{\top}$ at a spacetime point $(x_t,t)$. The rows of $W$ satisfy one linear
constraint, $s^{\top}W=\sum_cP_c\Delta_c^{\top}=0$.

\begin{proposition}\label{prop:forget}
Let $O$ be any $K\times K$ orthogonal matrix with $Os=s$. Then $OW$ satisfies the same constraint,
$s^{\top}(OW)=0$; it has the same pixel Gram matrix, $(OW)^{\top}(OW)=W^{\top}W$; and its class Gram matrix is
$(OW)(OW)^{\top}=O\,WW^{\top}O^{\top}$.
\end{proposition}
\begin{proof}
$O^{\top}s=O^{-1}s=s$, so $s^{\top}O=s^{\top}$ and $s^{\top}OW=s^{\top}W=0$. The two Gram identities follow from
$O^{\top}O=I$.
\end{proof}

So at a single point $\Gc^{xx}\propto W^{\top}W$ fixes the nonzero spectrum of $WW^{\top}$ but not its entries. For
$K=2$ the orthogonal maps fixing $s$ act as $\pm1$ on the line orthogonal to $s$, so $WW^{\top}$ is unchanged and
nothing is lost. For $K\ge3$ they form a copy of $O(K-1)$ acting on $s^{\perp}$, and they change which classes overlap.
The simplest case is a uniform posterior, $P_c=1/K$: then $s\propto(1,\dots,1)$ and every permutation matrix fixes it,
so a point at which the guidance directions of $A$ and $B$ are aligned has exactly the same $\Gc$ as one at which those
of $A$ and $C$ are. The same argument applies to the full spacetime block, because $\Gc=4(\nabla f)^{\top}(\nabla f)$
with $f^{\top}\nabla f=\tfrac12\nabla\sum_cP_c=0$. A rotation $O(x_t,t)$ that varies over spacetime, however, does not in
general turn the gradient of one posterior field into the gradient of another. The field as a whole is rigid:

\begin{proposition}[The field $\Gc$ fixes the posterior up to relabelling]\label{prop:rigid}
Assume (a) on some open set of spacetime $\nabla f$ has rank $K-1$, which requires $D+1\ge K-1$; (b) the posterior fields
$P$ and $P^{\prime}$ are real-analytic on the connected spacetime $\mathbb R^D\times(0,T]$, as the posterior of any
Gaussian-noised mixture is; (c) the classes are separable with $0/1$ labels, so that $f(x_t,t)\to e_c$ as $t\to0$ near
the support of class $c$. If $P^{\prime}$ gives the same $\Gc$ as $P$ at every spacetime point, then
$P^{\prime}(c\mid x_t)=P(\sigma(c)\mid x_t)$ for a permutation $\sigma$ of the labels.
\end{proposition}
\begin{proof}
Write $f^{\prime}$ for the square-root map of $P^{\prime}$. (1) $\Gc=4(\nabla f)^{\top}\nabla f$ has the same kernel as
$\nabla f$, and the same holds for $f^{\prime}$; equal metrics give $\ker\nabla f=\ker\nabla f^{\prime}$ and equal rank.
On a neighbourhood where the rank is $K-1$, $f$ is a submersion onto an open piece of $S^{K-1}$ and $f^{\prime}$ is
constant along its fibres, so $f^{\prime}=\varphi\circ f$ for a smooth map $\varphi$ between open pieces of the sphere.
(2) $\varphi$ is an isometry: every tangent vector at $f(x_t,t)$ is $w=(\nabla f)v$ for some $v$, and
$\lVert(\nabla\varphi)w\rVert^2=\lVert(\nabla f^{\prime})v\rVert^2=\tfrac14v^{\top}\Gc v=\lVert w\rVert^2$. A local
isometry of the round sphere is the restriction of an orthogonal map, so $f^{\prime}=Rf$ there for some $R\in O(K)$.
(3) $f^{\prime}-Rf$ is real-analytic and vanishes on an open set, so it vanishes on all of the connected spacetime.
(4) Both $f$ and $f^{\prime}$ take values in the non-negative orthant. Letting $t\to0$ near the support of class $c$,
$Re_c$ is a limit of points of $f^{\prime}$, hence non-negative. The $K$ vectors $Re_c$ are orthonormal and non-negative,
so they have disjoint supports; each is therefore a standard basis vector, and $R$ is a permutation matrix.
\end{proof}

The rank condition (a) is an assumption; it has not been checked on CIFAR-10. The proposition says that the pairing is
encoded in how $\Gc$ varies over spacetime, not that it can be read off: it gives no formula. In practice the pairing
is read off $M(t)$, which keeps it explicitly.

\subsection{The class part of a spacetime geodesic}\label{app:geodesics}

For a curve $\gamma:[0,1]\to\mathbb R^D\times(0,T]$, the length is
$\ell(\gamma)=\int_0^1\sqrt{\dot\gamma_s^{\top}\Gig(\gamma_s)\dot\gamma_s}\,ds$, the DiffED of two images is the length
of the geodesic between them \citep{karczewski2026spacetime}, and the class length is
$\ell_{\mathrm{cls}}(\gamma)=\int_0^1\sqrt{\dot\gamma_s^{\top}\Gc(\gamma_s)\dot\gamma_s}\,ds$.

\begin{proposition}[Pair-independent lower bound]\label{prop:geodesic}
For every curve $\gamma$ from $(x^a,t_a)$ to $(x^b,t_b)$,
\[
  \ell(\gamma)\;\ge\;\ell_{\mathrm{cls}}(\gamma)\;\ge\;2\arccos\sum_c\sqrt{P(c\mid x^a)\,P(c\mid x^b)} ,
\]
with each posterior taken at its endpoint's noise level. For endpoints with pure, different labels $A\ne B$ the right
side is $2\arccos0=\pi$, the same for every pair of classes.
\end{proposition}
\begin{proof}
The first inequality holds pointwise because $\Gig=\Gw+\Gc$ with $\Gw\succeq0$ (Appendix~\ref{app:metric-split}). By the
sphere form of Appendix~\ref{app:gcls-forms}, $\dot\gamma_s^{\top}\Gc\dot\gamma_s=4\lVert\tfrac{d}{ds}f(\gamma_s)\rVert^2$,
so $\ell_{\mathrm{cls}}(\gamma)$ is twice the Euclidean length of the curve $f\circ\gamma$ on the unit sphere. No curve on
the sphere is shorter than the great-circle arc between its endpoints, whose length is
$\arccos\langle f(x^a,t_a),f(x^b,t_b)\rangle=\arccos\sum_c\sqrt{P(c\mid x^a)P(c\mid x^b)}$.
\end{proof}

The proposition gives a bound, not the class length of the geodesic, for two reasons. The geodesic minimises the total
length $\ell$, not its class part, so $\ell_{\mathrm{cls}}$ of the geodesic can exceed $\pi$ by an amount that depends
on the pair. And DiffED anchors its endpoints at $t_{\min}>0$, where labels are not pure; there the bound is below $\pi$,
and lower for pairs whose leftover posteriors overlap, but that is a property of the two endpoints, not of the path.
Either way, the pure-label bound itself carries no information about which classes are close.

\subsection{The class Fisher mass}\label{app:fisher-mass}

Work in the coordinates of Appendix~\ref{app:dual-gram}, $u=x_t/\alpha_t=x_0+\nu\varepsilon$ with
$\nu=\sigma_t/\alpha_t=\snr_t^{-1/2}$. Since $u$ and $x_t$ determine each other, $I(c;x_t)=I(c;u)$.

\begin{proposition}[Class information rate]\label{prop:mass}
\[
  \frac{dI(c;x_t)}{d\,\snr_t}=\frac12\,\E_{x_t}\Big[\sum_cP_c\,\lVert\Delta_c\rVert^2\Big]=\frac12\,\E\big[\mathrm{tr}\,
  W^{\top}W\big],
\]
and the class Fisher mass per unit log-noise has three equal forms,
\[
  m(\nu)=-\frac{dI(c;x_t)}{d\log\nu}=\nu^2\,\E\big[\mathrm{tr}\,\Gc^{uu}\big]
  =\E_{c,x_t}\big\lVert\epsilon(x_t,c)-\epsilon(x_t)\big\rVert^2,
  \qquad
  \int_{-\infty}^{\infty}m(\nu)\,d\log\nu=I(c;x_0)\le\log K ,
\]
where $\epsilon(x_t,c)$ and $\epsilon(x_t)$ are the class-conditional and unconditional noise predictors.
\end{proposition}
\begin{proof}
\emph{Chain rule.} Expand $I(x_0,c;u)$ in two orders. Since $c\to x_0\to u$, $I(c;u\mid x_0)=0$ and
$I(x_0,c;u)=I(x_0;u)$; the other order gives $I(c;u)+I(x_0;u\mid c)$. Hence $I(c;u)=I(x_0;u)-I(x_0;u\mid c)$.

\emph{I--MMSE.} $\sqrt{\snr_t}\,u=\sqrt{\snr_t}\,x_0+\varepsilon$ is a standard Gaussian channel with signal-to-noise
ratio $\snr_t$, so $dI(x_0;u)/d\snr_t=\tfrac12\,\E\lVert x_0-\E[x_0\mid u]\rVert^2$ \citep{guo2005mutual}. Applied to each
class-conditional channel and averaged over $c$, $dI(x_0;u\mid c)/d\snr_t=\tfrac12\,\E\lVert x_0-\E[x_0\mid u,c]\rVert^2$.

\emph{Orthogonality.} $x_0-\E[x_0\mid u,c]$ is orthogonal to every function of $(u,c)$, so
$\E\lVert x_0-\E[x_0\mid u]\rVert^2=\E\lVert x_0-\E[x_0\mid u,c]\rVert^2+\E\lVert\Delta_c\rVert^2$, with $(c,u)$ drawn
jointly. Subtracting the two I--MMSE rates gives $dI(c;u)/d\snr_t=\tfrac12\,\E\lVert\Delta_c\rVert^2=\tfrac12\,
\E_{x_t}\big[\sum_cP_c\lVert\Delta_c\rVert^2\big]$, and $\sum_cP_c\lVert\Delta_c\rVert^2=\mathrm{tr}\,W^{\top}W$.

\emph{The three forms of $m$.} Since $\log\nu=-\tfrac12\log\snr_t$,
$m=-dI/d\log\nu=2\,\snr_t\,dI/d\snr_t=\snr_t\,\E\big[\sum_cP_c\lVert\Delta_c\rVert^2\big]$. In $u$, Tweedie's formula gives
$\nabla_u\log P_c=\Delta_c/\nu^2$, so $\Gc^{uu}=\sum_cP_c\Delta_c\Delta_c^{\top}/\nu^4$ and
$\nu^2\,\E[\mathrm{tr}\,\Gc^{uu}]=\E[\sum_cP_c\lVert\Delta_c\rVert^2]/\nu^2$, the same number. With the noise predictors
$\epsilon(x_t)=-\sigma_t\nabla_{x_t}\log p_t(x_t)$ and $\epsilon(x_t,c)=-\sigma_t\nabla_{x_t}\log p_t(x_t\mid c)$,
$\epsilon(x_t,c)-\epsilon(x_t)=-\sigma_t\nabla_{x_t}\log P_c=-(\alpha_t/\sigma_t)\Delta_c$ by Appendix~\ref{app:gcls-forms},
so $\E_{c,x_t}\lVert\epsilon(x_t,c)-\epsilon(x_t)\rVert^2=\snr_t\,\E\lVert\Delta_c\rVert^2$, again the same number.

\emph{Total.} $\int_{-\infty}^{\infty}m\,d\log\nu=I(c;u)\big|_{\nu\to0}-I(c;u)\big|_{\nu\to\infty}=I(c;x_0)-0$, and
$I(c;x_0)\le H(c)\le\log K$, with equality for deterministic labels and a uniform prior.
\end{proof}

The rate uses only the diagonal of $WW^{\top}$, $(WW^{\top})_{cc}=P_c\lVert\Delta_c\rVert^2$, so by
Proposition~\ref{prop:forget} it cannot tell which classes pair up.

\subsection{A check of the dual Gram identity on CIFAR-10}\label{app:dual-gram-check}

No class-conditional denoiser of CIFAR-10 is available, so the identity of Proposition~\ref{prop:dM} was tested on the
class-posterior field of a noise-conditioned classifier $q(c\mid x_t,t)$ (Appendix~\ref{app:classifier}), with
$q$ in place of $P$ on both sides. The guidance directions are then those of the classifier,
$\hat\Delta_c=(\sigma_t^2/\alpha_t)\nabla_{x_t}\log q(c\mid x_t,t)$ (Appendix~\ref{app:gcls-forms}).
\begin{itemize}
\item \emph{Left side.} $\pi_A\pi_BM_{AB}=\E_{x_t\sim p_t}[q_Aq_B]$ over all 10{,}000 forward-noised test images
  ($\pi_c=0.1$), differentiated in $\snr$ by a central difference over $t\pm0.01$, with the same clean image and the
  same noise draw at the three times.
\item \emph{Right side.} $\E[q_Aq_B\,\hat\Delta_A\cdot\hat\Delta_B]$ at $t$. For temperature-scaled logits $z$,
  $\nabla\log q_A=T^{-1}\big(\nabla z_A-\sum_kq_k\nabla z_k\big)$, so the right side needs only the $10\times10$ Gram matrix
  of the input gradients of the logits.
\item Levels $t=0.30,0.35,\dots,0.80$; two noise draws per image.
\end{itemize}
\emph{Reading rule} (fixed before the computation): the classifier's field is consistent with the identity if the
median of left side over right side, over the 45 off-diagonal pairs and the 11 levels, lies in $[0.8,1.25]$. On an exact
toy posterior (10 point-mass classes in 40 dimensions) the same code gives a median of $0.999$.

\emph{Result.} The median ratio is $0.91$ ($0.90$ with the temperatures smoothed across levels), with per-level medians
from $0.69$ to $1.05$: consistent. Input gradients were stored only for the first classifier, which the classifier of
Section~\ref{sec:classifier} later replaced (WRN-28-4, 100 epochs, horizontal flips only, no crops); the check uses that
one. It shows that the classifier's posteriors at different noise levels behave as one posterior field evolving under the
heat flow, not only as separately calibrated read-outs. It does not test the identity for the data's posterior
$P(c\mid x_t,t)$.

\section{Experimental details for Section~\ref{sec:experiments}}\label{app:experiments}

Every analysis below runs on stored sweeps. Each test had its statistic, null, power analysis and reading rule written
down before it was computed; power is reported beside every $p$-value, and Holm corrections are applied within each
family of tests that was registered together. The following conventions hold throughout.

\paragraph{Estimators.} For a network, $n_{AB}(t)$ counts the chains started in class $A$ whose output ResNet-56 labels $B$ (256 starts $\times$ 2 reverse replicas). For the exact posterior, $n_{AB}$ is the expected count on the same scale. Then
\begin{equation}
  D_{AB}=-\tfrac12\ln\frac{(n_{AB}+\tfrac12)(n_{BA}+\tfrac12)}{(n_{AA}+\tfrac12)(n_{BB}+\tfrac12)},\qquad
  \theta_{AB}=\arccos e^{-\max(D_{AB},0)} ;
\end{equation}
the pseudocount $\tfrac12$ is the Haldane--Anscombe correction of a log count ratio \citep{haldane1956estimation,anscombe1956estimating}. The prior $\pi$ is read from the class shares of the outputs at the top level, $t=0.97$. $\tstar(A\to B)$ is the first level at which $P(B\mid A,t)/\pi_B$ reaches $0.5$, interpolated linearly from the level before. A direction that has already crossed at $t=0.10$ is left-censored: it enters trees at $t=0.10$ and is left out of tests on $\tstar$.

\paragraph{Bootstrap.} A bootstrap replicate resamples the start images of every class with replacement. Sources run on the same starts use the same resampled indices, so they stay paired as they are in the data. We use 200 replicates for tests on $D$ and $\theta$ and 1{,}000 for tests on $\tstar$ and for the matrix test of Appendix~\ref{app:arch}. The bootstrap resamples starts, not training runs: it measures sweep noise for fixed trained networks.

\paragraph{Trees.} Trees are average-linkage (UPGMA) trees of the $\tstar$, $D$ or $\theta$ matrix. Two trees are the same when their rooted Robinson--Foulds distance is 0, and the support of a clade is the share of bootstrap replicates whose tree contains it.

\subsection{Noisy classifier}\label{app:classifier}

\paragraph{Training and evaluation.} The classifier is a WRN-28-4 \citep{zagoruyko2016wide} with GroupNorm, conditioned on a sinusoidal embedding of $\log\snr(t)$ through a per-block scale and shift. It is trained with cross-entropy on $(x_t,c)$, with $t\sim U(0.01,0.99)$ and fresh noise at every step, horizontal flips and 4-pixel reflected crops, SGD with a one-cycle schedule, batch 256 and an exponential moving average of the weights (0.999), for 300 epochs on 45{,}000 training images. The other 5{,}000 training images fit one temperature per noise level; after this calibration the expected calibration error is at most $0.017$ at every level in $t\in[0.10,0.90]$ (gate: $0.02$). Accuracy at $t=0.01$ is 88.4\%. The classifier is evaluated on the test images at 99 levels, $t=0.01,\dots,0.99$, with 8 noise draws per image and level. The K10 kernel uses $\pi_c=0.1$ and the same confident starts as the networks. At $t=0.51$ the classifier is interpolated between its levels $0.50$ and $0.51$, and it draws its own forward noise.

\begin{table}[h]
  \centering
  \small
  \caption{The noisy classifier against the networks, K10. A third-trained network's typical distance from the mean
    of the other eight is 0.014--0.023 in $\tstar$. Matrix and splits comparisons are at $t=0.51$ against U-ViT, DDPM++
    and NCSN++; ``within spread'' means that the classifier is closer to the networks' mean profile than the least
    typical network is (ratio below 1).}
  \label{tab:classifier}
  \begin{tabular}{@{}l l@{}}
    \toprule
    quantity & value \\
    \midrule
    $\tstar$ tree & identical to every network's \\
    $\tstar$ against the nine-network mean (38 pairs): RMS, offset, $r$ & 0.036, $-0.004$, 0.97 \\
    $\tstar$ against the full-data U-ViT: RMS, offset & 0.057, $-0.037$ \\
    7 pairs censored in at least one network & classifier $\tstar$ 0.08--0.15; \cls{cat}--\cls{dog} below 0.01 \\
    matrix shape, ratio to network spread ($\theta$ / $D$) & 0.67 / 0.88 (within spread) \\
    scale relative to the networks ($\theta$ / $D$) & 0.95--0.97 / 0.84--0.88 \\
    Pearson $r$ with each network ($\theta$ / $D$) & 0.95--0.98 / 0.93--0.96 \\
    splits graph, ratio to network spread ($\theta$ / $D$) & 0.54 / 0.79 (within spread) \\
    box test ($\theta$ / $D$): $p$, weight detected with 80\% power & 0.0005, 0.05 / 0.0005, 0.125 \\
    \cls{auto}+\cls{ship}+\cls{truck} box ($\theta$ / $D$) & 0.078 / 0.329; largest box, 100\% support \\
    \bottomrule
  \end{tabular}
\end{table}

\paragraph{Agreement with the networks.} Table~\ref{tab:classifier} collects the K10 comparisons. Below the shared \cls{auto}+\cls{ship}+\cls{truck} box, each network has secondary boxes of its own: \cls{cat}+\cls{frog} in U-ViT, \cls{airplane}+\cls{bird} and \cls{horse}+\cls{truck} in DDPM++, \cls{deer}+\cls{frog} in NCSN++. The classifier carries all of them, each at 66--100\% support, and adds none. In $\theta$, its mean-normalised RMS distance to DDPM++ and to U-ViT is 0.030 and 0.036, against 0.020 between those two networks and 0.054 between NCSN++ and either. Its largest normalised departures from the VP networks are a relatively longer \cls{frog}--\cls{ship} ($z\approx+3$) and \cls{airplane}--\cls{dog}. Against the exact posterior, the classifier's $D$ trees at $t=0.45$, $0.52$ and $0.60$ are identical, with $D$ 4--10\% lower.

\paragraph{Data amount and training length.} To separate the amount of data from the length of training, the same classifier was trained on each disjoint third of the training set (minus the calibration images) for the same number of optimiser steps as the full classifier, and once on one third for the same number of epochs (Table~\ref{tab:ladder}). The reading rule: the classifier tracks data like the networks if its shift between a third and the full set is positive at one-sided $p<0.05$ and within a factor of two of the networks' shift, which is $+0.033$ on the 38 pairs that all nine third-trained networks resolve (the full-data U-ViT against their mean). The classifier's shift is $+0.044$ (SE 0.002; $t$ test with 2 degrees of freedom, one-sided $p=0.0012$, power 1.00 at the networks' shift), a ratio of 1.34: it tracks data like the networks. On the 8 resolved animal--animal pairs it is $+0.083$, against the networks' $+0.079$. A third-trained classifier is about ten points less accurate at $t=0.10$. Training three times longer on the same third moves the crossings the other way, by $-0.012$, and lowers held-out accuracy. The verdict is conditional: the third-trained classifiers miss the calibration gate at $t\le0.30$ (largest error 0.026--0.033), where the animal crossings lie.

\begin{table}[h]
  \centering
  \small
  \caption{Classifier data ladder. $m$ is the mean $\tstar$ over the 38 pairs resolved by all nine third-trained
    networks; the offset is against the nine-network mean. Bootstrap SE of $m$: 0.002--0.003.}
  \label{tab:ladder}
  \begin{tabular}{@{}l r r r r@{}}
    \toprule
    training set & images & accuracy at $t{=}0.10$ & $m$ & offset \\
    \midrule
    full & 45{,}000 & 0.841 & 0.397 & $-0.004$ \\
    third A & 14{,}998 & 0.742 & 0.352 & $-0.049$ \\
    third B & 14{,}971 & 0.744 & 0.351 & $-0.050$ \\
    third C & 15{,}031 & 0.753 & 0.354 & $-0.047$ \\
    third A, $\tfrac13$ of the steps & 14{,}998 & 0.770 & 0.364 & $-0.037$ \\
    \bottomrule
  \end{tabular}
\end{table}

\paragraph{Cost.} The classifier trained and was evaluated on one RTX 4090 in 59 minutes (\$0.88). The first classifier, without crops, which it replaced, took 88 minutes (\$1.30). The ladder took about 3.5 hours (\$3.10). For comparison, one network's K10 sweep ($5{,}120$ chains $\times$ 35 levels) takes about 21 GPU-hours for NCSN++, 27 for DDPM++ and 36 for the U-ViT.

\subsection{Architectures and noise schedules}\label{app:arch}

\paragraph{Sweeps.} DDPM++ is swept with the U-ViT's sampler (Euler--Maruyama) and the U-ViT's reverse noise, so the two share forward and reverse noise. NCSN++ maps the VP state $x$ one-to-one onto the VE state $y=(x/\sqrt{\bar\alpha}+1)/2=x_0+\sigma_{\mathrm{VE}}\varepsilon$, with $\sigma_{\mathrm{VE}}=\sqrt{1-\bar\alpha}/(2\sqrt{\bar\alpha})$, so the forward path is shared exactly, and then runs its own predictor with its own reverse noise. Each level is snapped to the nearest of its 1{,}000 trained noise scales (spacing 0.86\%); the top level, above the trained $\sigma_{\max}$, enters only the prior. Before the sweep, the one-step denoised images of DDPM++ and NCSN++ agreed at $r\ge0.994$ at $t=0.20$, $0.41$ and $0.61$, and changing the batch size changed at most 0.16\% of labels.

\paragraph{Trees.} The speciation-time tree is the same in the three networks, with bootstrap support of at least 70\% at every node except \cls{frog}+(\cls{bird},\cls{deer}): 64\% in U-ViT, 78\% in DDPM++ and 86\% in NCSN++. At $t=0.41$ and $0.51$ the $D$ and $\theta$ trees of every network are the speciation-time tree.

\paragraph{Matrix test.} For each pair of sources we test whether the two 45-entry matrices differ beyond sweep noise: a Hotelling $F$ test on the 45 paired differences (full), the same test on the mean-normalised differences (shape), and a normal test on the log ratio of the mean distances (scale). Holm is over the three network pairs. Power is reported as the RMS relative difference detected 80\% of the time in the observed direction ($\mathrm{rms}_{80}$) and the single-entry difference detected 80\% of the time ($\mathrm{single}_{80}$). The primary level is $t=0.51$ and the primary coordinate $\theta$; $D$ is read by the same rule (Table~\ref{tab:matrix}).

\begin{table}[h]
  \centering
  \small
  \caption{Matrix agreement between architectures at $t=0.51$ (test starts, 256 per class). ``obs'' is the observed
    RMS difference relative to the mean distance, and ``noise'' the RMS that sweep noise alone produces. The last three
    rows compare each network with the exact posterior (descriptive). ``same'': the same matrix within resolution in
    $\theta$ and $D$; ``scale'' and ``shape'': different beyond noise, mainly in that respect.}
  \label{tab:matrix}
  \begin{tabular}{@{}l l l l l l l@{}}
    \toprule
    pair & $\theta$ full $p$ (Holm) & $\theta$ obs / noise / $\mathrm{rms}_{80}$ & $\theta$ $\mathrm{single}_{80}$ & scale ratio, $p$ & $D$ full $p$ (Holm) & reading \\
    \midrule
    U-ViT vs DDPM++ & 0.53 (0.57) & 0.020 / 0.033 / 0.018 & 0.095 & $\theta$: 1.001, 0.86 & 0.49 (0.49) & same \\
    U-ViT vs NCSN++ & 0.16 (0.48) & 0.057 / 0.056 / 0.045 & 0.147 & $\theta$: 1.022, 0.11 & 0.11 (0.32) & same \\
    DDPM++ vs NCSN++ & 0.29 (0.57) & 0.056 / 0.056 / 0.047 & 0.136 & $\theta$: 1.021, 0.13 & 0.20 (0.41) & same \\
    \midrule
    U-ViT vs posterior & 0.015 & 0.047 / 0.042 / -- & -- & $D$: 1.074, 0.007 & -- & scale \\
    DDPM++ vs posterior & 0.002 & 0.044 / 0.042 / -- & -- & $D$: 1.070, 0.009 & -- & scale \\
    NCSN++ vs posterior & 0.009 & 0.078 / 0.052 / -- & -- & $D$: 1.021, 0.48 & -- & shape \\
    \bottomrule
  \end{tabular}
\end{table}

\paragraph{Other levels of the window.} At the other window levels, $t=0.44$--$0.75$ (Holm over the 6--9 eligible levels of each pair), $\theta$ rejects once: DDPM++ against NCSN++ at $t=0.535$, driven by \cls{airplane}--\cls{frog}, which is longer in NCSN++. $D$ rejects 7 times at 6 levels, 5 of them involving NCSN++. A post-hoc null that compares one network with itself, its two reverse replicas taken as two sources, rejects at $p<0.05$ in 4--12\% of draws in $\theta$ and in 7--17\% in $D$. The test is therefore roughly calibrated in $\theta$ and mildly anti-conservative in $D$, and we read these $D$ rejections as weak.

\paragraph{Generated starts.} We repeated the sweep from each network's own samples (128 per class, ResNet-56
confidence $\ge0.99$), the protocol of earlier forward--backward work. The $D$ and $\theta$ trees at $t=0.41$ and $0.51$
are unchanged. The speciation-time tree of NCSN++ differs by one move of \cls{frog}, at a node with 32\% support (the
competing node has 26\% in U-ViT). The three matrices are the same within resolution in $\theta$ and $D$ (full
$p=0.21$--$0.54$; $\mathrm{rms}_{80}$ 3.9--5.8\%). Here each network's starts are resampled independently: a post-hoc
calibration showed that a shared resample rejects 33--37\% of the time when the start images differ, against 6\% with
independent resamples. Against each network's own test-start sweep, generated starts change the geometry by as much as
two disjoint halves of the test starts differ from each other, except that the mean $D$ rises by 15\% (U-ViT) and 12\%
(DDPM++).

\paragraph{Splits graphs.} \cls{auto}+\cls{ship}+\cls{truck} against the rest is a box in all three networks at 100\%
support, in $\tstar$ and in $D$ (weight 0.39, 0.43 and 0.45 in $D$), and the only box that all three share in $D$ and in
$\theta$. NCSN++ has the worst circular fit (relative residual 0.10, against 0.07).

\subsection{Ultrametric test}\label{app:ultra}

\paragraph{Test.} The statistic is $u=\sum_{\text{triples}}(\text{longest side}-\text{middle side})$ over the 120 triples
of classes, which is 0 for an exact ultrametric. The null is the average-linkage cophenetic matrix of the observed
matrix (the closest ultrametric of that kind) plus Gaussian noise with the full $45\times45$ bootstrap covariance, 5{,}000
draws. A level is resolved when all 45 distances exceed 3 bootstrap standard errors. Power: one root-level edge of the
null ultrametric is lengthened by $g$, which opens a gap in the 8 triples that contain it; $g_{80}$ is the smallest gap
detected 80\% of the time, as a share of the mean edge. Rule: the primary source is the full-data U-ViT at $t=0.51$ in
$D$; a source is ``not ultrametric across the window'' if $p<0.05$ at two thirds or more of the resolved window levels.
$\tstar$ is not tested, because 13 of its 45 entries are left-censored.

\paragraph{Calibration.} On a planted exact ultrametric with the full-data U-ViT's noise at $t=0.51$, refitted and tested
1{,}000 times, the test rejects in 5.8\% of experiments in $D$ (95\% interval 4.5--7.4\%) and 5.6\% in $\theta$
(4.3--7.2\%). With each network's own noise it rejects in 5.7\% (DDPM++) and 4.8\% (NCSN++) in $D$, and in 3.9\% in
$\theta$ for both.

\begin{table}[h]
  \centering
  \small
  \caption{Ultrametric test at $t=0.51$ ($p$ floor 0.0002), and the number of resolved window levels that reject. Holm
    over the six U-ViT and posterior sources: 0.0012 everywhere; over DDPM++ and NCSN++: 0.0004 ($D$) and 0.0008
    ($\theta$).}
  \label{tab:ultra}
  \begin{tabular}{@{}l l l l l@{}}
    \toprule
    source & $D$: $p$ & $\theta$: $p$ & $g_{80}$ ($D$ / $\theta$) & rejecting levels \\
    \midrule
    full-data U-ViT & 0.0008 & 0.0004 & 0.78 / 0.20 & 4 of 4 \\
    DDPM++ & 0.0002 & 0.0006 & 0.79 / 0.19 & 5 of 5 \\
    NCSN++ & 0.0002 & 0.0004 & 0.78 / 0.19 & 4 of 4 \\
    nine third-trained (mean) & 0.0002 & 0.0002 & 0.60 / 0.18 & 5 of 5 \\
    third A & 0.0002 & 0.0002 & 0.70 / 0.20 & 4 of 4 \\
    third B & 0.0002 & 0.0002 & 0.70 / 0.20 & 5 of 5 \\
    third C & 0.0002 & 0.0002 & 0.72 / 0.18 & 4 of 4 \\
    exact posterior & 0.0002 & 0.0002 & 0.62 / 0.15 & 9 of 9 \\
    \bottomrule
  \end{tabular}
\end{table}

\paragraph{Results.} Every source rejects at the primary level and at every resolved window level, in $D$ and in
$\theta$ (Table~\ref{tab:ultra}); the full-data U-ViT also rejects at all 9 window levels in both coordinates, resolved or
not. In $D$ the test is weak against a departure on a single pair ($g_{80}$ is 60--78\% of the mean edge), but the
observed departure is spread over many triples: for the full-data U-ViT at $t=0.51$, $u=32.7$ against a null mean of 20.7
and a 95th percentile of 25.7.

\paragraph{Leaving one class out (descriptive).} Removing any single class still leaves $p<0.05$ at every resolved level
in every network source, with one exception: the full-data U-ViT without \cls{airplane} at $t=0.43$ ($p=0.088$).
\cls{Airplane} is the class whose removal most often lowers the excess most (4 of 4 resolved levels in the full-data
U-ViT, 3 of 5 in the nine-network mean); \cls{frog} takes most other levels. The worst triple at $t=0.51$ is
\cls{airplane}/\cls{bird}/\cls{frog} in the full-data U-ViT, the nine-network mean and the posterior (full-data U-ViT:
excess gap 1.13 against a null mean of 0.18), and in DDPM++ in both coordinates. In DDPM++, too, no single class restores
an ultrametric, and \cls{airplane} is the modal class (4 of 5 resolved levels in $D$). NCSN++ is the exception: its worst
triples in $D$ (\cls{auto}/\cls{dog}/\cls{frog} and \cls{auto}/\cls{frog}/\cls{ship}) rest on its few
\cls{auto}$\leftrightarrow$\cls{dog} confusions (14 and 10, against 23 and 25 in the U-ViT), and its removal pattern is
split among \cls{airplane}, \cls{bird}, \cls{deer} and \cls{horse}. Removing no single class restores an ultrametric there
either.

\subsection{Splits graphs}\label{app:splits}

\paragraph{Fit and test.} For each matrix we fit the least-squares circular split network, the network that NeighborNet
estimates \citep{bryant2004neighbor}. Over all $9!/2=181{,}440$ circular orderings of the ten classes, the 45 circular
splits are fitted by non-negative least squares and the best ordering is kept (found by a screen that matched exhaustive
search in every checked case). A box split is a split with positive weight that conflicts with a split of the K10 tree.
The statistic $W$ is the total weight of the box splits. The null is the K10 tree with free branch lengths fitted to the
source, plus Gaussian noise with the bootstrap covariance, 2{,}000 draws; this null is a tree but not an ultrametric.
Power: the source's largest box is added to the null tree with weight $w$, and $w_{80}$ is the smallest weight detected
80\% of the time. The support of a split is the share of bootstrap replicates in which it has positive weight
(descriptive).

\begin{table}[h]
  \centering
  \small
  \caption{Box test at $t=0.51$ ($p$ floor 0.0005). A$+$S$+$T: weight of the \cls{auto}+\cls{ship}+\cls{truck}
    split, at 100\% support in every source and coordinate.}
  \label{tab:splits}
  \begin{tabular}{@{}l l l l l@{}}
    \toprule
    & \multicolumn{2}{c}{$D$} & \multicolumn{2}{c}{$\theta$} \\
    \cmidrule(lr){2-3}\cmidrule(l){4-5}
    source & $W$, $p$ ($w_{80}$) & A$+$S$+$T & $W$, $p$ ($w_{80}$) & A$+$S$+$T \\
    \midrule
    nine third-trained (mean) & 1.10, 0.0005 (0.30) & 0.47 & 0.28, 0.0005 (0.15) & 0.083 \\
    third A & 1.16, 0.0005 (0.33) & 0.45 & 0.32, 0.0025 (0.18) & 0.086 \\
    third B & 0.99, 0.0005 (0.35) & 0.45 & 0.26, 0.005 (0.15) & 0.080 \\
    third C & 1.13, 0.0005 (0.33) & 0.48 & 0.29, 0.001 (0.18) & 0.084 \\
    full-data U-ViT & 1.06, 0.0005 (0.40) & 0.39 & 0.29, 0.004 (0.18) & 0.065 \\
    exact posterior & 1.05, 0.0005 (0.33) & 0.35 & 0.27, 0.001 (0.10) & 0.079 \\
    noisy classifier & 0.98, 0.0005 (0.13) & 0.33 & 0.29, 0.0005 (0.05) & 0.078 \\
    DDPM++ & 1.13, 0.0005 (0.40) & 0.43 & 0.27, 0.0045 (0.18) & 0.068 \\
    NCSN++ & 1.01, 0.0005 (0.38) & 0.45 & 0.29, 0.041 (0.23) & 0.085 \\
    \bottomrule
  \end{tabular}
\end{table}

\paragraph{Boxes.} Every source has boxes beyond noise in $D$ and in $\theta$ (Table~\ref{tab:splits}), and every
rejection survives Holm within its family (the six U-ViT and posterior sources; DDPM++ and NCSN++). NCSN++ in $\theta$ is
the weakest ($p=0.041$), as expected for the network that shares no reverse noise with the others. In $D$,
\cls{auto}+\cls{ship}+\cls{truck} is the largest box everywhere; it sits beside the tree's own \cls{airplane}+\cls{ship}
split (0.45 in the nine-network mean). In $\theta$, \cls{airplane}+\cls{bird} is as large in the nine-network mean (0.094,
87\% support) and is present in all three thirds; the largest $\theta$ box is \cls{cat}+\cls{frog} in the full-data U-ViT
(0.090, 94\%), \cls{airplane}+\cls{bird} in DDPM++ (0.075) and \cls{deer}+\cls{frog} in NCSN++ (0.110, 89\%). The other
boxes of the nine-network mean in $D$ are \cls{airplane}+\cls{bird} (0.15, 85\%), \cls{horse}+\cls{truck} (0.14, 79\%;
0.02 in the posterior), and \cls{frog} moving within the animals (\cls{deer}+\cls{frog} 0.08, \cls{cat}+\cls{dog}+\cls{frog}
0.07). All eight box splits with weight $\ge0.02$ in the nine-network mean have positive weight in every third, but only
\cls{auto}+\cls{ship}+\cls{truck} has at least 70\% support in all three. Relative to the tree, the boxes are 35--45\%
smaller in $\theta$ than in $D$: the boxes' share of the internal weight falls from 0.47 to 0.29 in the nine-network mean.

\paragraph{Shared structure (descriptive).} The share of the total split weight that sits in internal splits (tree plus
boxes) rather than on terminal edges, at $t=0.51$: in $\theta$, 0.18 (nine-network mean), 0.17 (full-data U-ViT), 0.17
(DDPM++), 0.20 (NCSN++) and 0.14 (posterior); in $D$, 0.56, 0.48, 0.56, 0.50 and 0.53. Across noise levels the $\theta$
share grows, from 0.10 at $t=0.41$ to 0.35 at $t=0.77$ in the posterior, and from 0.12 to 0.25 at $t=0.66$ in the
nine-network mean.

\subsection{Euclidean comparison}\label{app:euclid}

\paragraph{Tests.}
\emph{Embedding.} For a distance matrix $\Delta$ in a given coordinate, the negative mass
$\nu_-=-\sum_{\lambda<0}\lambda/\sum|\lambda|$ of the eigenvalues of $B=-\tfrac12J\Delta^{\circ2}J$ ($J$ the centring
matrix, $\Delta^{\circ2}$ the entrywise square) is zero exactly when $\Delta$ embeds in a Euclidean space
\citep{schoenberg1938metric}. The null is the closest Euclidean configuration plus bootstrap noise, 4{,}000 draws, with
Holm over the eligible levels of a source; $\nu_{80}$ is the true negative mass detected with 80\% power. The null is
conservative, so rejections are safe, and passes are weak where $\nu_{80}$ is large. We test $D$, $\sqrt D$, $\theta$ and
the chord $\sqrt{2(1-e^{-D})}$, and the positive semidefiniteness of $e^{-D}$ itself, which unit vectors require.
\emph{Triangle inequality.} For every triple and level, the excess of the longest side over the sum of the other two is
compared with its bootstrap distribution, with Holm over all triples and levels of a source.
\emph{Dimension.} Flat configurations in $\mathbb R^d$, $d=1,\dots,K-2$, are fitted to $\theta$ by generalised least
squares, with $p$ by simulation that includes the effect of the estimated covariance; $d_{\min}$ is the smallest $d$ with
$p\ge0.05$, and the configuration needs all $K-1=9$ dimensions when even $d=8$ is rejected.
\emph{Sphere or flat.} The same fit on the unit sphere $S^d$, which has the same number of parameters.

\begin{table}[h]
  \centering
  \small
  \caption{K10 Euclidean tests. Embedding: Holm-rejected levels out of eligible levels, with the median window
    $\nu_{80}$. Triangle: Holm rejections among all triples and levels. $\theta$, $\sqrt D$, the chord and $e^{-D}$ are
    never rejected for embedding in these sources ($\nu_{80}$ 0.004--0.06), with one marginal chord exception in one
    single network. $^{\dagger}$One $\theta$ rejection in one single network is an artefact: both short sides have
    $D\le0$, where $\theta$ is clipped to 0.}
  \label{tab:euclid}
  \begin{tabular}{@{}l l l l@{}}
    \toprule
    source & embedding of $D$ & triangle ($D$ / $\theta$) & 9 dimensions at \\
    \midrule
    nine third-trained (mean) & 9 of 13 (0.10) & 1 / 0 & $t\le0.51$ \\
    full-data U-ViT & 3 of 11 (0.14) & 0 / 0 & $t\le0.51$ \\
    DDPM++ & 0 of 12 (0.12) & 0 / 0 & $t\le0.51$ \\
    NCSN++ & 1 of 11 (0.13) & 0 / 0 & $t\le0.48$ \\
    exact posterior & 10 of 27 (0.11) & 32 / 0 & $t\le0.61$ \\
    single third-trained networks & 7 of 9 reject & 0--1 / 0$^{\dagger}$ & $t\lesssim0.46$--$0.51$ \\
    \bottomrule
  \end{tabular}
\end{table}

\paragraph{Results.} $D$ fails to embed mostly where classes cross and beyond, from $t\approx0.41$, and its negative mass
grows with $t$ in every source (Table~\ref{tab:euclid}). The one triangle violation in the networks is
$D(\cls{airplane},\cls{frog})>D(\cls{airplane},\cls{bird})+D(\cls{bird},\cls{frog})$ at $t=0.61$ in the nine-network
mean (excess 58\% of the long side, $z=4.4$), also seen in two single networks. The posterior's 32 violations are at
$t=0.64$--$0.82$, mostly the same triple, plus \cls{frog}--\cls{ship} through \cls{bird}, \cls{cat} or \cls{auto}. The
power to see a violation is better in $\theta$ (median detectable excess 21--32\% of the long side) than in $D$
(56--75\%), so $\theta$'s passes are informative. DDPM++ and NCSN++ give the same picture: $\theta$, $\sqrt D$, the chord
and $e^{-D}$ embed at every level, and neither network violates the triangle inequality beyond noise in any coordinate.
$D$ fails to embed in NCSN++ at $t=0.51$; in DDPM++ it passes, but only weakly ($\nu_{80}=0.12$).

\paragraph{Dimension and curvature.} $\theta$ needs all nine flat dimensions up to $t=0.51$ in the networks and up to
$t=0.61$ in the posterior, where no window level is noise-limited; in the networks it falls to 6--8 dimensions by
$t=0.54$--$0.61$. A two-dimensional map of $\theta$ shows 33--47\% of the spread at $t=0.41$--$0.51$. At full dimension
both a flat and a spherical configuration fit. At the few testable levels below full dimension the sphere test has
power of about 6\%, so curvature is not decided.




\end{document}